\documentclass[10pt,twocolumn,letterpaper]{article}
\usepackage[pagenumbers]{cvpr}
\usepackage{fix-cm}
\usepackage{array,tabularx,threeparttable,colortbl}
\definecolor{table-section}{HTML}{F1F3F5}
\definecolor{table-delta}{HTML}{287A5B}

\newcommand{\method}{SpaceNeXt}
\renewcommand{\paragraph}[1]{\vspace{2pt}\noindent\textbf{#1}\ }
\newcommand{\para}[1]{\noindent\textbf{#1}\ }

\usepackage{balance}
\definecolor{cvprblue}{rgb}{0.21,0.49,0.74}
\definecolor{spacenavy}{HTML}{174B75}
\usepackage[breaklinks,colorlinks,allcolors=cvprblue]{hyperref}
\hypersetup{
  pdftitle={SpaceNeXt: Spatial Understanding Is All About Language-Geometry Consistency},
  pdfauthor={Yunheng Li, Hao Li, Yi Zhang, Yanqing Sheng, Qibin Hou, Ming-Ming Cheng}
}

\title{\method{}: Spatial Understanding Is All About\\ Language-Geometry Consistency}
\makeatletter
\patchcmd{\@title}{\method}{\textcolor{spacenavy}{\method}}{}{}
\patchcmd{\@maketitle}{\Large}{\fontsize{17}{20}\selectfont}{}{}
\patchcmd{\@maketitle}{\vskip .375in}{\vskip .25in}{}{}
\patchcmd{\@maketitle}{\vspace*{24pt}}{\vspace*{15pt}}{}{}
\makeatother

\author{%
  Yunheng Li\textsuperscript{1},\enspace
  Hao Li\textsuperscript{3},\enspace
  Yi Zhang\textsuperscript{4},\enspace
  Yanqing Sheng\textsuperscript{1},\enspace
  Qibin Hou\textsuperscript{1,2,}\thanks{Corresponding author.},\enspace
  Ming-Ming Cheng\textsuperscript{1,2}\\[3pt]
  {\normalsize \textsuperscript{1}VCIP, CS, Nankai University\qquad
   \textsuperscript{2}NKIARI, Shenzhen Futian}\\
  {\normalsize \textsuperscript{3}Nanyang Technological University\qquad
   \textsuperscript{4}Tsinghua University}\\
  {\normalsize\itshape\hypersetup{urlcolor=black}%
   \href{mailto:yunhengli@mail.nankai.edu.cn}{yunhengli@mail.nankai.edu.cn},
   \href{mailto:houqb@nankai.edu.cn}{houqb@nankai.edu.cn}}\\[2pt]
  {\normalsize\urlstyle{same}\hypersetup{urlcolor=spacenavy}%
   \textbf{Project page:} \url{https://spacenext-si.github.io/}}%
}

\begin{document}
\setcounter{footnote}{1}
\maketitle

\begin{abstract}
Previous spatial understanding approaches typically rely on vision-language models (VLMs) to generate spatial answers either directly from video or with the aid of geometric features and tools.
However, we observe that these methods often give different answers to semantically equivalent questions about the same scene, revealing an inconsistency between their predictions and the geometry of the referenced objects that is a key bottleneck for their performance.
In this paper, we propose \method{}, a new framework that explicitly establishes language-geometry consistency by identifying each referenced instance and lifting its observations into a shared 3D space.
We show that this strategy can unify diverse spatial tasks by focusing the VLM on instance identification for geometric computation instead of learning task-specific answer mappings or tool-use policies.
With a frozen 27B VLM, \method{} achieves an average score of 85.9 on ReVSI-1K, outperforming GPT-6-Astra and the evaluated spatial agents.
Trained on only 17K examples, \mbox{\method{}-4B} achieves 76.5 on full ReVSI and 86.5 on VSTI-Bench, surpassing the strongest open-source baseline on both. It also outperforms evaluated baselines on \mbox{OST-Bench}, \mbox{OVO-S-Bench}, and \mbox{OSI-Bench}.
\end{abstract}

\section{Introduction}
\label{sec:intro}
\begin{figure}[t]
\centering
\setlength{\abovecaptionskip}{2pt}
\includegraphics[width=\columnwidth]{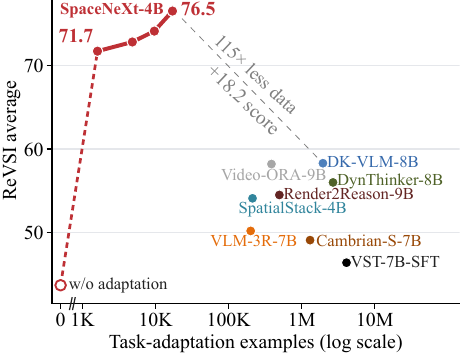}
\vspace{-4mm}
\caption{\textbf{Performance vs. task-adaptation data.} With 17K examples, \method{}-4B achieves 76.5 on full ReVSI, outperforming prior open-source models trained with substantially more data.}
\label{fig:performance}
\end{figure}

\begin{figure*}[t]
\centering
\begin{minipage}[b]{0.565\textwidth}\centering
\includegraphics[width=\linewidth,trim=0 {1.21in} 0 0,clip]{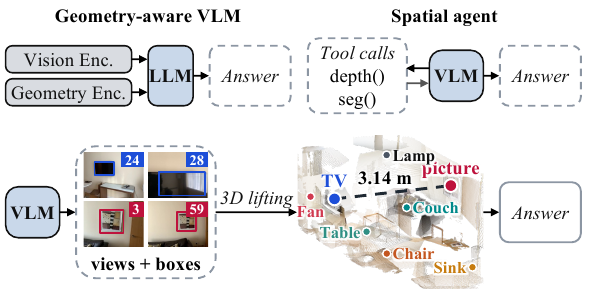}\\[-1pt]
{\small (a) Existing methods predict answers}\\[1pt]
\textcolor[HTML]{D1D5DB}{\rule{\linewidth}{0.4pt}}\\[1pt]
\includegraphics[width=\linewidth,trim=0 0 0 {0.83in},clip]{figures/comparison_a.pdf}\\[-1pt]
{\small (b) \method{} computes answers}
\end{minipage}\hfill
\vrule width 0.4pt\hfill
\begin{minipage}[b]{0.41\textwidth}\centering
\includegraphics[width=\linewidth]{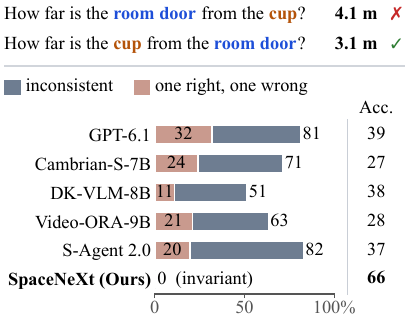}\\[-1pt]
{\small (c) Effect of swapping the two objects}
\end{minipage}
\caption{\textbf{Predicting vs.\ computing spatial answers.}
\textbf{(a)} VLMs generate answers.
\textbf{(b)} \method{} computes answers from instance geometry.
\textbf{(c)} Order inconsistency measures the fraction of pairs whose answers change after swapping the two objects. It exceeds 50\% for every baseline, while \method{} is order-invariant by construction. Red marks pairs with exactly one correct answer (One correct), with correctness defined by a relative error of at most 10\% against GT. See the supplementary material for details.}
\label{fig:comparison}
\end{figure*}

Spatial understanding is essential for physical intelligence, supporting embodied agents~\cite{savva2019habitat}, robotics~\cite{ichter2023saycan,zitkovich2023rt2,huang2023voxposer}, and
augmented reality~\cite{engel2023aria} through the estimation of object geometry and spatial relations~\cite{chen2024spatialvlm}.
Despite substantial advances in visual recognition and language reasoning, current vision-language models (VLMs) still struggle with spatial understanding~\cite{fu2024blink,wang2024spatialeval}, particularly from video~\cite{yang2025thinking,zhang2026revsi}.
A central challenge is to go beyond object recognition, localizing the referenced instances and establishing their relationships in a shared 3D space, even when they never appear together in a single video frame.

Most existing methods train VLMs to answer spatial questions directly, particularly by scaling up spatial instruction-tuning data to millions or even billions of examples~\cite{chen2024spatialvlm,cheng2024spatialrgpt,ray2025sat,zhang2025spar,deng2025internspatial,yang2025vst,cai2026sensenova,yang2025cambrians}.
However, final-answer supervision does not explicitly constrain predictions to follow scene geometry, and models trained on larger spatial datasets do not necessarily perform better (Fig.~\ref{fig:performance}).
To introduce explicit geometric structure, geometry-aware approaches~\cite{fan2025vlm3r,wu2025spatialmllm,miao2026geoweaver} augment VLM representations with features from pretrained geometry models, such as VGGT~\cite{wang2025vggt} and CUT3R~\cite{wang2025cut3r}.
While these features improve spatial understanding, geometry remains a latent input to answer prediction rather than an explicit basis for computing the requested spatial properties.
Building on tool-augmented visual reasoning~\cite{gupta2023visprog,suris2023vipergpt}, recent spatial agents use VLMs to plan calls to perception and geometric computation tools~\cite{dai2026sagent,cho2026spatialclaw,gong2026sagent2}.
Although these agents obtain geometric measurements with tools, the final answer is still generated by the VLM, which may misinterpret or disregard these measurements~\cite{cho2026spatialclaw,gong2026sagent2}.

Our key insight is that diverse spatial tasks, despite differences in their questions and answer formats, share a common foundation in language-geometry consistency, which requires answers to be determined by the geometry of the referenced instances.
Once these instances are identified and their geometry is recovered, distances, sizes, directions, and other spatial quantities can be computed directly.
In contrast, existing approaches require VLMs to learn task-specific answer mappings or tool-use policies whose complexity can grow with task diversity.
More critically, supervising answers or tool calls does not ensure language-geometry consistency.
As shown in Fig.~\ref{fig:comparison}(c), although distance is symmetric, swapping the two objects in a question changes the answers of every evaluated baseline for at least half of the pairs, violating order invariance, a necessary condition of language-geometry consistency.

In this paper, we propose \method{}, a new framework that unifies spatial tasks by explicitly establishing language-geometry consistency and concentrating task adaptation on consistent instance identification instead of task-specific answer mappings or tool-use policies.
Specifically, for each object referenced in a question, a VLM selects informative views and localizes the same physical instance in each, producing a compact set of frame indices and bounding boxes.
Frozen segmentation and geometry models then lift these observations into instance-level geometry in a shared 3D space.
Multiple views provide complementary coverage of partially visible objects, and the shared space makes objects seen in different frames directly comparable.
Computing answers directly from instance geometry, rather than generating them with the VLM, improves interpretability as each result can be traced to its supporting observations.

With a frozen 27B VLM, \method{} achieves 85.9 on ReVSI-1K, outperforming spatial agents using the same backbone.
Trained on only 17K examples without tool-use trajectories, \method{}-4B achieves 76.5 on full ReVSI, exceeding the strongest evaluated open-source baseline by 18.2.
It also achieves 86.5 on VSTI-Bench, outperforming the evaluated baselines, and leads the compared models on OST-Bench, OVO-S-Bench, and OSI-Bench.
Our main contributions are summarized below.
\begin{itemize}
    \item We identify language-geometry consistency as a common foundation of diverse spatial tasks, and show that existing methods do not maintain it.
    \item We propose \method{}, a new framework that unifies spatial tasks by establishing language-geometry consistency through instance identification and 3D lifting, with answers computed directly from instance geometry and traceable to their supporting observations.
    \item We show that this framework supports both a training-free 27B VLM and a 4B model adapted with only 17K training examples, achieving state-of-the-art results on ReVSI and four additional spatial benchmarks.
\end{itemize}

\section{Related Work}
\label{sec:related}

\paragraph{Vision-Language Models for Spatial Understanding.}
Efforts to improve spatial understanding in VLMs focus on enhancing spatial supervision and incorporating geometric representations.
Data-driven approaches convert geometric annotations into spatial question-answer supervision~\cite{chen2024spatialvlm,cheng2024spatialrgpt,ray2025sat,zhang2025spar,deng2025internspatial} and broaden spatial training through task-specific adaptation strategies and larger, more diverse datasets~\cite{yang2025vst,ouyang2025spacer,wang2025mindcube,li2026spatialladder,cai2026sensenova,yang2025cambrians}.
Representation-driven approaches expose the model to geometric information beyond conventional visual features, using region-level depth information~\cite{cheng2024spatialrgpt} or features from pretrained reconstruction models such as VGGT~\cite{wang2025vggt} and CUT3R~\cite{wang2025cut3r}.
These features are integrated through visual-geometric fusion or token-level feature allocation before language decoding~\cite{fan2025vlm3r,wu2025spatialmllm,zheng2025vgllm,zhang2026spatialstack,zhao2025spacemind,li2026geothinker,miao2026geoweaver}.
Beyond video inputs, 3D-aware VLMs further encode scene geometry through point-cloud features, 3D position embeddings, bird's-eye-view renderings, or reconstruction objectives~\cite{hong20233dllm,huang2024leo,zhu2025llava3d,zheng2025video3dllm,qi2026gpt4scene,wang2025ross3d}.
Both directions improve spatial answer prediction through richer supervision or geometric inputs, but the answer is still generated by the VLM.
\method{} instead focuses the VLM on instance identification and computes geometric answers explicitly from instance geometry.

\paragraph{Tool-Augmented Visual Reasoning.}
Program-based approaches compose perception and computation through executable code~\cite{gupta2023visprog,suris2023vipergpt,subramanian2023codevqa}, while other tool-augmented systems use language models to select and invoke external functions~\cite{yao2023react,schick2023toolformer,wu2023visualchatgpt,yang2023mmreact,lu2023chameleon,shen2023hugginggpt,gao2024clova,hu2024sketchpad}, and some train VLMs on tool-use trajectories to learn when and how to call tools~\cite{yang2023gpt4tools,liu2023llavaplus}.
For spatial reasoning, prior work lifts images with pretrained 3D models~\cite{ma2024spatialpin}, synthesizes spatial programs over a dynamic API~\cite{marsili2025vadar}, or uses language models as agents for 3D grounding~\cite{yang2024llmgrounder,yuan2024zsvg3d,xu2024vlmgrounder,li2025seeground}.
Recent spatial agents further introduce hierarchical tools, stateful execution, and persistent scene memory for geometric evidence~\cite{dai2026sagent,cho2026spatialclaw,gong2026sagent2}.
Unlike program-based approaches that generate question-specific code, \method{} focuses VLM adaptation on cross-view instance identification and computes geometric answers using fixed task functions.

\paragraph{Visual Grounding across Images and 3D Scenes.}
Language-guided perception models associate object descriptions with image regions~\cite{kamath2021mdetr,li2022glip,minderer2022owlvit,liu2024groundingdino,li2024cascadeclip,li2025densevlm,jiang2026rexomni,yu2026groundingpi,liang2026wevisone}, while promptable segmentation extends object masks across video frames~\cite{ravi2025sam2,carion2025sam3}.
Grounding has also been integrated into multimodal language models, which output boxes or masks for referred objects within dialogue~\cite{peng2023kosmos2,chen2023shikra,you2024ferret,lai2024lisa,rasheed2024glamm}, and extended to videos, where referring and reasoning segmentation localize the referred object across frames~\cite{wu2022referformer,yan2024visa,yuan2026sa2va}.
In 3D scenes, grounding methods localize or select language-referred instances within a supplied scene representation~\cite{chen2020scanrefer,achlioptas2020referit3d,zhang2023multi3drefer,jain2022butddetr,wu2023eda,zhu2023vista}, and recent zero-shot approaches reason over such scenes with language models or 2D VLMs~\cite{yuan2024zsvg3d,xu2024vlmgrounder,li2025seeground}.
In all these settings, the grounded region is the final output.
In contrast, \method{} takes only RGB video as input and uses consistent instance identification as a shared step for downstream spatial computation.

\begin{figure*}[t]
\centering
\includegraphics[width=\textwidth]{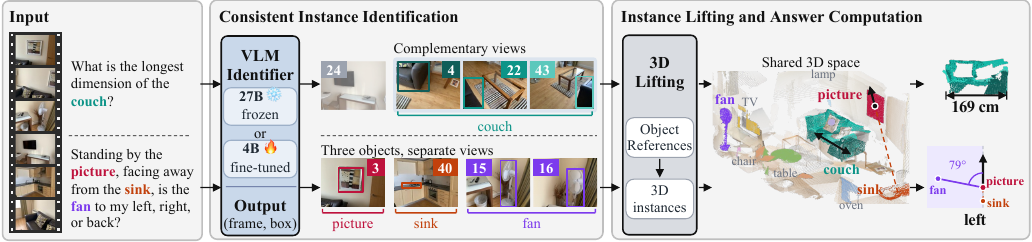}
\vspace{-4mm}
\caption{\textbf{Overview of \method{}.} A VLM identifies each referenced instance across frames, and 3D lifting turns these object references into 3D instances in a shared space, where task functions compute the answer. Complementary views recover the full couch for its size (top), and the picture, sink, and fan, observed in separate frames, are related for direction (bottom).}
\label{fig:framework}
\end{figure*}

\section{Method}
\label{sec:method}

We present \method{}, a framework that unifies spatial tasks by identifying the objects referenced in a question, lifting them into a common 3D space, and computing answers from their geometry.
As illustrated in Fig.~\ref{fig:framework}, a VLM identifies instances across video views, frozen segmentation and geometry models lift their observations into 3D, and task-specific functions compute geometric answers without further VLM decoding.
The framework supports both a frozen VLM and a compact model adapted with frame-box and count supervision.

\subsection{Language-Geometry Consistency}
\label{sec:formulation}
Let $\mathcal V$ be a video and $q$ a spatial question of task type $\tau$ (\eg, distance, size, or relative direction), with object references $r_1,\ldots,r_k$.
A task adapter obtains the task type $\tau$ and object references $r_i$ from provided metadata when available, and otherwise extracts them from the question using task-specific templates.
Direct-answer VLMs generate answers from $\mathcal V$ and $q$ under final-answer supervision, without explicitly specifying which instances the prediction is based on or how it is derived from their geometry.
However, for tasks with a defined geometric computation, the answer is determined by the geometry of the referenced instances.
Let $P_i\subset\mathbb R^3$ denote the geometry of the physical instance referenced by $r_i$.
The answer is then
\begin{equation}
 y=h_\tau(P_1,\ldots,P_k),
 \label{eq:consistency}
\end{equation}
where $h_\tau$ evaluates the requested geometric property or relation under the applicable measurement conventions, including object roles, units, and reference frames.
We refer to this relation between language references, instance geometry, and spatial answers as language-geometry consistency.
It requires both referential consistency, whereby observations associated with each reference belong to the same physical instance across views, and
answer-geometry consistency, whereby the answer agrees with the geometric computation specified by the question.

For tasks computed from instance geometry, \method{} separates instance identification, geometric lifting, and answer computation,
\begin{equation}
\mathcal S_i=G_\theta(\mathcal V,r_i),
\quad
\hat P_i=L_\phi(\mathcal V,\mathcal S_i),
\quad
\hat y=h_\tau(\hat P_1,\ldots,\hat P_k).
\label{eq:decomposition}
\end{equation}
Here, the VLM $G_\theta$ returns frame indices and bounding boxes of the referenced instance across views, and $L_\phi$ lifts these observations into 3D using frozen segmentation and geometry models.
Instance-based geometric tasks share $G_\theta$ and $L_\phi$, while $h_\tau$ specifies how answers are computed from the estimated instance geometry.
By construction, these answers are consistent with that geometry, while their correctness depends on instance identification, geometric estimation, and observation coverage.
We describe $G_\theta$, $L_\phi$, and $h_\tau$ in Secs.~\ref{sec:identification}, \ref{sec:lifting}, and~\ref{sec:computation}, respectively.

\subsection{Consistent Instance Identification}
\label{sec:identification}
The identifier $G_\theta$ resolves an object reference $r_i$ to a physical instance and returns its frame-box observations across views as
\begin{equation}
 \mathcal S_i=\{(t_{ij},b_{ij})\}_{j=1}^{m_i},
 \label{eq:observations}
\end{equation}
where $t_{ij}$ is a frame index, $b_{ij}$ is the bounding box of the instance in that frame, and $m_i$ is the number of selected views.
Each identification request concerns one object reference, so the output format is independent of the task type and the number of objects in the question.
All boxes in $\mathcal S_i$ must refer to the same physical instance rather than to different objects of the same category, so $r_i$ retains the attributes or context from the question needed to distinguish it.
This identification procedure handles both partially visible objects and objects that never share a view.
First, complementary views capture different parts of partially visible objects, improving the coverage available for geometric estimation.
Second, because each instance is identified independently, objects observed in different frames, including ones that never appear together, can still be related once lifted into the shared 3D space, as shown in Fig.~\ref{fig:framework}.
We instantiate $G_\theta$ with either a frozen VLM or an adapted VLM.

\para{Training-free identification.}
A frozen VLM performs instance identification in a coarse-to-fine manner.
Video frames are first arranged in temporal order into thumbnail grids, from which the VLM selects frames containing the target instance.
Then, the selected frames are provided at their original resolution for bounding-box prediction.

\para{Trained identification.}
A compact VLM receives the ordered video frames and one object reference, and jointly predicts frame indices and bounding boxes in a single autoregressive generation.
Training targets are constructed from projected 3D instance annotations or verified pseudo-boxes, with views selected for visibility and complementarity.
The model is trained with the standard autoregressive loss on frame-box observations for identification and counts with supporting frames for counting, without other spatial-answer labels or tool-use trajectories.

\subsection{Instance Lifting}
\label{sec:lifting}
The lifting module $L_\phi$ converts each instance's observations into a 3D point set using frozen segmentation~\cite{carion2025sam3} and geometry models~\cite{lin2025da3}.
The geometry model jointly processes the sampled video frames once, estimating a metric depth map $D_t$, intrinsics $K_t$, and a camera-to-world pose $(R_t,\mathbf t_t)$ for each input frame $t$.
These estimates are reused across instances and questions for the same video.
For instance $i$, the predicted boxes in $\mathcal S_i$ seed mask propagation over $\mathcal T_i$, which contains the seed frames and 16 uniformly sampled support frames.
Each pixel $\mathbf u$ in mask $M_{it}$ is lifted into the shared 3D space as
\begin{equation}
\mathbf p_t(\mathbf u)
=R_t\bigl[D_t(\mathbf u)K_t^{-1}\tilde{\mathbf u}\bigr]+\mathbf t_t,
\qquad t\in\mathcal T_i,
\label{eq:lift}
\end{equation}
where $\tilde{\mathbf u}=(u,v,1)^{\top}$ denotes pixel $\mathbf u$ in homogeneous coordinates.
Since $G_\theta$ associates the seed observations with an instance and the segmentation model propagates its masks to support frames, no separate cross-view matching step is used. Their lifted points are merged into
\begin{equation}
\hat P_i=\bigcup_{t\in\mathcal T_i}
\bigl\{\mathbf p_t(\mathbf u)\mid M_{it}(\mathbf u)=1\bigr\}.
\label{eq:pointset}
\end{equation}
The resulting point sets of all referenced instances lie in the same metric coordinates, which allows the task functions to compare them directly even when the instances never appear in the same frame.

\begin{figure*}[t]
\centering
\captionsetup{skip=3pt}
\includegraphics[width=\textwidth]{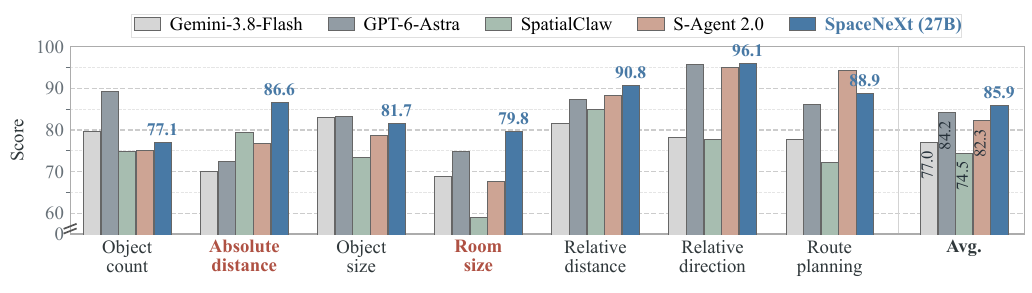}
\vspace{-6mm}
\caption{\textbf{Training-free comparison on ReVSI-1K.} SpatialClaw, S-Agent~2.0, and \method{} share Qwen3.8-27B and 64 input frames. Results for Gemini-3.8-Flash and GPT-6-Astra are taken from~\cite{gong2026sagent2}. \method{} leads overall and on four tasks.}
\label{fig:revsi-reference-comparison}
\end{figure*}

\subsection{Geometry-Consistent Answer Computation}
\label{sec:computation}
For geometric tasks, $h_\tau$ computes answers from lifted instance geometry and scene-level evidence without VLM decoding.
For example, the distance between two instances is
\begin{equation}
 d(\hat P_a,\hat P_b)=\min_{\mathbf p\in\hat P_a,\,\mathbf q\in\hat P_b}\|\mathbf p-\mathbf q\|_2,
 \label{eq:distance}
\end{equation}
which measures the gap between observed object surfaces rather than between their centers.
Relative distance compares $d$ across candidates, while object size is the longest side of a gravity-aligned 3D bounding box.
Relative direction uses the signed horizontal angle between facing and target directions, with instance positions estimated by coordinate-wise medians within and across views.
Room size is estimated from the scene's horizontal footprint, with a conservative scalar correction based on a 2.0\,m door-height prior when supported by consistent observations
from at least two views.
For route planning, a rule-based parser extracts the start, initial heading, ordered waypoints, and destination from the question, and the VLM localizes the corresponding instances using the full question and role labels.
Deterministic tools then construct a BEV traversability map, run A* through the ordered waypoints, and convert path directions into turn sequences.
Counting, which requires recalling all instances in the video rather than the geometry of referenced ones, is predicted directly by the VLM.
Each geometry-based answer can be traced back to its supporting observations and intermediate geometry, so that errors can be attributed to instance identification, segmentation, or geometry estimation.
Task-function details are provided in the supplement.

\section{Experiments}
\label{sec:experiments}
\raggedbottom
\begin{table*}[t]
  \centering
  \small
  \setlength{\abovecaptionskip}{2pt}
  \setlength{\tabcolsep}{2pt}
  \renewcommand{\arraystretch}{1.0}
    \begin{tabularx}{\textwidth}{@{}%
      >{\raggedright\arraybackslash}p{0.26\textwidth}%
      *{9}{>{\centering\arraybackslash}X}@{}}
      \toprule
      & & &
      \multicolumn{4}{c}{Numerical Answer} &
      \multicolumn{3}{c}{Multiple-Choice Answer} \\
      \cmidrule(lr){4-7}\cmidrule(l){8-10}
      Method & Rank & Avg. & Count &
      \mbox{\footnotesize Abs. Dist.} & \mbox{\footnotesize Obj. Size} &
      \mbox{\footnotesize Room Size} & \mbox{\footnotesize Rel. Dist.} &
      \mbox{\footnotesize Rel. Dir.} & Route \\
      \midrule
      \multicolumn{10}{l}{\textbf{Proprietary VLMs}} \\
      GPT-5.2~\cite{openai2025gpt52} & -- & 50.9 & 56.2 & 41.5 & 73.9 & 63.0 & 48.4 & 34.9 & 38.2 \\
      Gemini-3-Flash~\cite{google2025gemini3flash} & -- & 57.6 & 65.7 & 53.1 & 77.6 & 52.8 & 64.6 & 47.9 & 41.8 \\
      Gemini-3-Pro~\cite{google2025gemini3pro} & -- & 60.9 & 60.1 & 54.7 & 79.3 & 51.9 & 68.1 & 56.0 & 56.4 \\
      \midrule
      \multicolumn{10}{l}{\textbf{General-purpose open-source VLMs}} \\
      Qwen3-VL-8B~\cite{bai2025qwen3vl} & 13 & 49.1 & 40.4 & 52.3 & 69.0 & 45.1 & 57.1 & 39.5 & 40.5 \\
      Qwen3.5-9B~\cite{qwen2026qwen35} & 11 & 51.6 & 38.8 & 58.1 & 67.9 & 45.2 & 58.9 & 47.9 & 44.4 \\
      InternVL3.5-8B~\cite{wang2025internvl35} & 15 & 47.9 & 43.3 & 54.6 & 64.2 & 47.6 & 45.0 & 36.3 & 44.4 \\
      \midrule
      \multicolumn{10}{l}{\textbf{Spatially specialized models}} \\
      Cambrian-S-7B~\cite{yang2025cambrians} & 14 & 49.1 & 48.4 & 60.5 & 65.5 & 46.7 & 37.1 & 48.5 & 37.0 \\
      VST-7B-SFT~\cite{yang2025vst} & 16 & 46.4 & 35.4 & 52.6 & 67.9 & 47.2 & 49.2 & 36.9 & 35.4 \\
      Spatial-MLLM-4B~\cite{wu2025spatialmllm} & 17 & 29.2 & 41.5 & 40.0 & 53.1 & -- & 30.7 & 39.2 & -- \\
      VLM-3R-7B~\cite{fan2025vlm3r} & 12 & 50.2 & 42.0 & 61.4 & 64.6 & 51.1 & 46.2 & 49.2 & 36.9 \\
      Cambrian-P-7B~\cite{yang2026cambrianp} & 10 & 52.0 & 41.4 & 68.3 & 66.7 & 45.9 & 40.2 & 48.7 & 53.1 \\
      SpatialStack-4B~\cite{zhang2026spatialstack} & 9 & 54.1 & 36.3 & 64.6 & 63.2 & 54.4 & 62.9 & 47.7 & 49.6 \\
      GeoWeaver-5B~\cite{miao2026geoweaver} & 7 & 54.9 & 38.0 & 63.4 & 63.6 & 54.2 & 65.3 & 46.9 & 53.1 \\
      GeoWeaver-10B~\cite{miao2026geoweaver} & 4 & 57.5 & 42.6 & 66.8 & 69.8 & 50.9 & 64.4 &
      \underline{52.4} & \underline{55.4} \\
      Render2Reason-9B~\cite{wu2026render2reason} & 8 & 54.5 & 42.2 & 74.0 & 67.3 &
      58.5 & 41.3 & 51.6 & 46.6 \\
      DynThinker-8B~\cite{cao2026dynthinker} & 5 & 56.0 & 37.6 & 67.0 & 70.8 & 59.2 & 64.7 & 48.9 & 44.0 \\
      GeoThinker-8B~\cite{li2026geothinker} & 6 & 55.9 & 37.9 & \underline{74.7} &
      67.6 & 57.1 & 61.8 & 47.8 & 44.7 \\
      Video-ORA-9B~\cite{li2026orarl} & 3 & 58.2 & \underline{48.8} &
      69.1 & \underline{72.7} &
      51.1 & \underline{66.3} & 49.9 & 49.8 \\
      DK-VLM-8B~\cite{su2026dkvlm} & 2 & \underline{58.3} & 42.2 & 70.6 &
      \underline{72.7} & \underline{61.0} &
      65.5 & 48.4 & 47.7 \\
      \midrule
      \rowcolor{table-section}
      \textbf{\method{}-4B} & \textbf{1} &
      \textbf{76.5} & \textbf{61.0} &
      \textbf{83.1} & \textbf{72.8} &
      \textbf{84.4} & \textbf{83.0} &
      \textbf{88.4} & \textbf{62.7} \\
      \bottomrule
    \end{tabularx}
  \caption{\textbf{Full ReVSI results.} Methods use their reported input budgets. Missing task predictions are shown as ``--'' and receive zero credit in Avg. Ranking and highlighting are restricted to the displayed open-source models.}
  \label{tab:performance-revsi}
\end{table*}

\subsection{Experimental Setup}
\label{sec:experimental-setup}

\paragraph{Training data.}
We construct training data using only scenes from the training splits of ARKitScenes~\cite{baruch2021arkitscenes}, ScanNet~\cite{dai2017scannet}, ScanNet++~\cite{yeshwanth2023scannetpp}, 3RScan~\cite{wald2019rio}, and MultiScan~\cite{mao2022multiscan}.
Each identification example contains 64 ordered RGB frames and up to three frame-box observations of one referenced instance.
Targets are obtained from depth-supported instance projections or pseudo-boxes proposed and verified by GPT-6.1, with views selected for visibility and diversity.
After filtering, the training mixture contains 16,960 examples, including 12,453 identification examples and 4,507 counting examples.
We supervise counts and supporting frames because counting concerns all category instances rather than one referenced object.
No other spatial-answer labels or tool-use trajectories are used.
Further details are provided in the supplementary material.

\paragraph{Implementation details.}
The training-free configuration uses a frozen Qwen3.8-27B to first select views and then localize instances, while \method{}-4B jointly predicts frame indices and boxes from the ordered video.
Both use greedy decoding and retain at most three seed views per referenced instance.
We fine-tune the language backbone of Qwen3.5-4B~\cite{qwen2026qwen35} for two epochs with a global batch size of 16 and a peak learning rate of $10^{-5}$, keeping the visual encoder and multimodal aligner frozen.
We use the SAM~3.1 release of SAM~3~\cite{carion2025sam3} and DA3~\cite{lin2025da3} for instance segmentation and shared scene geometry, respectively, with both models frozen and all task functions fixed.
Our task metadata includes only question types and object descriptions from the questions, with no ground-truth answers or scene annotations.
ReVSI uses 64 input frames, while additional benchmarks follow their prescribed visual budgets. For online evaluation, all modules access only observations available by the query time.

\paragraph{Benchmarks and metrics.}
We evaluate \method{}-4B on full ReVSI~\cite{zhang2026revsi}, comprising 6,616 questions across seven spatial tasks.
Numerical questions use mean relative accuracy (MRA)~\cite{yang2025thinking} and multiple-choice questions use exact-match accuracy. Num. and MC report their respective task-family means, while Avg. averages all seven tasks.
Training-free comparisons use ReVSI-1K, the fixed 1,000-question subset released with S-Agent~2.0~\cite{gong2026sagent2}, with the same Qwen3.8-27B backbone for our framework and the compared
spatial agents.
We also evaluate transfer to VSTI-Bench~\cite{fan2025vlm3r}, OST-Bench~\cite{lin2025ostbench}, OVO-S-Bench~\cite{li2026ovosbench}, and OSI-Bench~\cite{wu2025osibench} under their respective protocols.
For the corrected VSTI release, Num. averages two numerical types and MC averages seven multiple-choice types, including three each for relative position and relative distance. Avg. averages all nine types.
Unless noted otherwise, bold and underlined scores denote the best and second-best results per group, with ranks based on unrounded averages.

\begingroup
\flushbottom
\widowpenalty=10000
\setlength{\dbltextfloatsep}{16pt plus 2pt minus 2pt}
\subsection{Main Results}
\label{sec:main-results}
\paragraph{Training-free comparison.}
Fig.~\ref{fig:revsi-reference-comparison} shows that \method{} reaches 85.9 on ReVSI-1K without additional training, exceeding S-Agent~2.0~\cite{gong2026sagent2} by 3.6 and SpatialClaw~\cite{cho2026spatialclaw} by 11.4 with the same backbone and input frames.
Its largest gains over the strongest reference per task are 7.1 on absolute distance and 4.8 on room size, highlighting its strength in geometric measurement.
The gains are not uniform, as object size and counting trail both proprietary references, and route planning trails S-Agent~2.0.

\begin{table*}[!t]
  \centering
  \setlength{\abovecaptionskip}{2pt}
  \begingroup
  \small
  \setlength{\tabcolsep}{1.5pt}
  \renewcommand{\arraystretch}{1.12}
  \newcommand{\tabledelta}[1]{\,{\color{table-delta}\textbf{(#1)}}}
  \begin{tabularx}{\textwidth}{@{}%
    >{\raggedright\arraybackslash}Xc%
    >{\raggedright\arraybackslash}Xcc%
    >{\raggedright\arraybackslash}Xc@{}}
    \toprule
    \multicolumn{2}{c}{\textbf{OST-Bench}} &
    \multicolumn{3}{c}{\textbf{OVO-S-Bench}} &
    \multicolumn{2}{c}{\textbf{OSI-Bench}} \\
    \cmidrule(r{5pt}){1-2}\cmidrule(l{0pt}r{5pt}){3-5}\cmidrule{6-7}
    Method & Overall & Method & L1 & L2 & Method & Avg. \\
    \midrule
    Spatial-MLLM-4B~\cite{wu2025spatialmllm} & 26.8 &
    VST-7B-RL~\cite{yang2025vst} & 45.7 & 44.2 &
    Qwen3-VL-4B~\cite{bai2025qwen3vl} & 21.1 \\
    Qwen2.5-VL-7B~\cite{bai2025qwen25vl} & 41.2 &
    Qwen3-VL-4B~\cite{bai2025qwen3vl} & 43.3 & 48.2 &
    LLaVA-OneVision-7B~\cite{li2024llavaonevision} & 25.7 \\
    VLM-3R-7B~\cite{fan2025vlm3r} & 42.9 &
    InternVL3.5-8B~\cite{wang2025internvl35} & 45.9 & 45.8 &
    Ovis2-4B~\cite{lu2024ovis} & 25.9 \\
    InternVL2.5-8B~\cite{chen2024internvl25} & 44.6 &
    GLM-4.6V-Flash-9B~\cite{hong2025glm45v} & 44.6 & 48.0 &
    InternVL3.5-8B~\cite{wang2025internvl35} & 28.5 \\
    Qwen2.5-VL-7B (FT)~\cite{bai2025qwen25vl} & 54.0 &
    Qwen3.5-4B~\cite{qwen2026qwen35} & 45.4 & 48.2 &
    Qwen3-VL-8B~\cite{bai2025qwen3vl} & 31.2 \\
    SPARGen-7B~\cite{quan2026spargen} & 56.0 &
    RynnBrain-8B~\cite{dang2026rynnbrain} & 45.3 & \underline{50.3} &
    Spatial-MLLM-4B~\cite{wu2025spatialmllm} & 31.3 \\
    InternVL2.5-8B (FT)~\cite{chen2024internvl25} & \underline{57.4} &
    Qwen3.5-9B~\cite{qwen2026qwen35} & \underline{47.5} & 49.4 &
    VLM-3R-7B~\cite{fan2025vlm3r} & \underline{40.3} \\
    \midrule
    \rowcolor{table-section}
    \textbf{\method{}-4B} &
    \textbf{65.4}\tabledelta{+8.0} &
    \textbf{\method{}-4B} &
    \textbf{58.9}\tabledelta{+11.4} &
    \textbf{50.9}\tabledelta{+0.6} &
    \textbf{\method{}-4B} &
    \textbf{42.0}\tabledelta{+1.7} \\
    \bottomrule
  \end{tabularx}
  \endgroup
  \caption{\textbf{Results on OST-Bench, OVO-S-Bench, and OSI-Bench.}
  Methods are ordered by increasing score within each benchmark, using the L1/L2 mean for OVO-S. Underlining marks the strongest baseline for each metric, and parentheses report our gains.}
  \label{tab:generalization-summary}
\end{table*}

\begin{table}[!t]
  \centering
  \small
  \setlength{\abovecaptionskip}{2pt}
  \setlength{\tabcolsep}{1pt}
  \renewcommand{\arraystretch}{1.08}
  \footnotesize
    \begin{tabularx}{\columnwidth}{@{}%
      >{\raggedright\arraybackslash}p{88pt}%
      *{6}{>{\centering\arraybackslash}X}@{}}
      \toprule
      Method & Avg. & AD & CD & CDir & RP & RD \\
      \midrule
      \multicolumn{7}{l}{\textbf{Proprietary model}} \\
      GPT-6-Astra~\cite{wang2026astraspatial} & 79.4 &
      68.8 & 42.5 & 58.9 &
      94.6 & 86.8 \\
      \midrule
      \multicolumn{7}{l}{\textbf{General-purpose VLMs}} \\
      Qwen3.5-4B~\cite{qwen2026qwen35} & 61.0 &
      42.2 & 23.8 & 44.0 & 77.3 & 69.1 \\
      Qwen3.5-9B~\cite{qwen2026qwen35} & 61.7 &
      43.1 & 25.1 & 43.2 & 74.1 & 74.0 \\
      \midrule
      \multicolumn{7}{l}{\textbf{Spatially specialized VLMs}} \\
      Cambrian-P-7B~\cite{yang2026cambrianp} & 60.5 &
      39.1 & 29.3 & 51.7 & 60.6 & 81.0 \\
      Cambrian-S-7B~\cite{yang2025cambrians} & 61.0 &
      33.7 & 25.9 & 45.5 & 65.1 & \underline{82.8} \\
      SpaceMind-10B~\cite{zhao2025spacemind} & 61.2 &
      46.5 & 26.4 & 47.9 & 64.3 & 79.0 \\
      SpatioLM-U-8B~\cite{wu2026spatiolm} & 61.2 &
      45.2 & 30.7 & 53.5 & 68.9 & 71.7 \\
      Q-GeoMem-7B~\cite{gao2026qgeomem} & 62.5 &
      46.5 & 28.8 & 40.7 & 71.4 & 77.3 \\
      SpatialStack-4B~\cite{zhang2026spatialstack} & 62.5 &
      41.7 & 26.4 & 45.6 & 73.5 & 76.2 \\
      Spatial-Interactor-8B~\cite{yao2026spatialinteractor} & 63.3 &
      41.0 & \underline{31.4} & 46.7 & 81.2 & 69.1 \\
      VLM-3R-7B~\cite{fan2025vlm3r} & 68.0 &
      37.5 & 29.4 & 59.9 & 86.5 & 75.2 \\
      SenseNova-SI-1.3-8B~\cite{cai2026sensenova} & 68.0 &
      \underline{48.1} & 25.0 & 55.8 & 87.7 & 73.4 \\
      GeoThinker-F-8B~\cite{li2026geothinkerf} & \underline{73.4} &
      40.8 & 31.1 & \underline{74.5} & \textbf{92.9} & 78.5 \\
      \midrule
      \rowcolor{table-section}
      \textbf{\method{}-4B } &
      \textbf{86.5} &
      \textbf{69.7} &
      \textbf{88.4} &
      \textbf{97.4} &
      \underline{89.6} &
      \textbf{84.9} \\
      \bottomrule
    \end{tabularx}
  \caption{\textbf{Results on VSTI-Bench.}
  Open-source models use corrected labels.
  AD, CD, CDir, RP, and RD denote absolute distance, camera displacement,
  camera direction, relative position, and relative distance, respectively.
  }
  \label{tab:performance-vsti}
\end{table}

\paragraph{Results on ReVSI.}
Tab.~\ref{tab:performance-revsi} shows that \method{}-4B achieves 76.5 on full ReVSI, outperforming all compared general-purpose and spatially specialized VLMs.
Notably, it exceeds the strongest geometry-aware baseline, DK-VLM-8B~\cite{su2026dkvlm}, by 18.2 and the strongest proprietary reference, Gemini-3-Pro~\cite{google2025gemini3pro}, by 15.6.
The gains are particularly pronounced in relative direction and relative distance, exceeding the strongest open-source baseline for each task by 36.0 and 16.7, respectively.
Beyond instance-level relations, the 23.4 improvement in room size highlights gains in scene-level measurement.
By contrast, object-size performance is comparable to the strongest open-source baseline and remains below Gemini-3-Pro, indicating larger benefits for spatial relations than for object extent estimation.

\paragraph{Results on Additional Benchmarks.}
We evaluate the same \method{}-4B checkpoint on four additional benchmarks without further training.
Tab.~\ref{tab:generalization-summary} shows that \method{}-4B reaches 65.4 on OST-Bench, exceeding InternVL2.5-8B~\cite{chen2024internvl25} and Qwen2.5-VL-7B~\cite{bai2025qwen25vl} by 8.0 and 11.4, respectively, despite both baselines being fine-tuned on OST~\cite{lin2025ostbench}.
On OVO-S-Bench, \method{}-4B exceeds the strongest compact baselines by 11.4 on L1 and 0.6 on L2, while achieving a 1.7 gain on outdoor OSI-Bench.

Tab.~\ref{tab:performance-vsti} shows that \method{}-4B achieves 86.5 on VSTI-Bench, surpassing GeoThinker-F-8B~\cite{li2026geothinkerf} by 13.1.
By computing camera motion from estimated poses, \method{} achieves 88.4 on camera displacement and 97.4 on camera direction, surpassing the strongest open-source baselines by 57.0 and 22.9, respectively.
For object relations, relative distance improves over the strongest open-source baseline by 2.1, while relative position remains 3.3 below GeoThinker-F.
This is partly because GeoThinker-F benefits from in-domain VSTI training, whereas our method struggles to resolve near-far relations between objects with overlapping spatial ranges.

\subsection{Ablation Studies}
\label{sec:ablation-studies}
\setcounter{topnumber}{2}

\paragraph{Component ablation.}
Tab.~\ref{tab:ablation-grounding} examines supervision and geometric computation with the same Qwen3.5-4B backbone.
Answer SFT improves direct answering from 46.4 to 49.9, while adding the geometric pipeline without adaptation lowers the average to 43.7.
Our method reaches 76.5 under matched training conditions, exceeding Answer SFT by 26.6 overall, with gains of 20.8 on numerical tasks and 34.3 on multiple-choice tasks.
These results support combining instance-oriented adaptation with explicit geometric computation, rather than relying on answer supervision or the geometric pipeline alone.

\begin{table}[!t]
  \centering
  \small
  \setlength{\abovecaptionskip}{2pt}
  \setlength{\tabcolsep}{2pt}
  \renewcommand{\arraystretch}{1.15}
  \begin{tabularx}{\columnwidth}{@{}%
    >{\raggedright\arraybackslash}p{0.52\columnwidth}%
    *{3}{>{\centering\arraybackslash}X}@{}}
    \toprule
    Fine-tuning target & Num. & MC & Avg. \\
    \midrule
    \multicolumn{4}{@{}l}{\textit{VLM generates the answer}} \\
    \quad None (frozen) & 49.6 & 42.2 & 46.4 \\
    \quad Answers & 54.5 & 43.7 & 49.9 \\
    \midrule
    \multicolumn{4}{@{}l}{\textit{Geometric pipeline computes the answer}} \\
    \quad None (frozen) & 40.9 & 47.3 & 43.7 \\
    \rowcolor{table-section}
    \quad \textbf{Identification + counts (Ours)} &
    \textbf{75.3} & \textbf{78.0} & \textbf{76.5} \\
    \bottomrule
  \end{tabularx}
  \caption{\textbf{Component ablation on ReVSI.} All configurations use Qwen3.5-4B and 64 frames. Both fine-tuned models use the same scenes, 17K examples, and optimization settings.}
  \label{tab:ablation-grounding}
\end{table}

\begin{table}[!t]
  \centering
  \small
  \setlength{\abovecaptionskip}{2pt}
  \setlength{\tabcolsep}{2pt}
  \renewcommand{\arraystretch}{1.12}
  \begin{tabularx}{\columnwidth}{@{}%
    >{\centering\arraybackslash}p{0.16\columnwidth}%
    *{5}{>{\centering\arraybackslash}X}@{}}
    \toprule
    \mbox{\footnotesize Max views} &
    \mbox{\footnotesize Abs. Dist.} &
    \mbox{\footnotesize Obj. Size} &
    \mbox{\footnotesize Rel. Dist.} &
    \mbox{\footnotesize Rel. Dir.} &
    Avg. \\
    \midrule
    1 & 81.9 & 60.5 & 74.9 & 87.1 & 73.1 \\
    2 & 83.7 & 65.9 & 76.8 & \textbf{90.2} & 75.3 \\
    \rowcolor{table-section}
    \textbf{3} & 83.1 & \textbf{72.8} & \textbf{83.0} & 88.4 &
    \textbf{76.5} \\
    4 & \textbf{83.8} & 66.8 & 79.2 & 89.0 & 75.0 \\
    \bottomrule
  \end{tabularx}
  \caption{\textbf{Training seed-view budget on ReVSI.} Models are trained with different maximum seed views per instance, excluding support frames for mask propagation. The 16 support frames are fixed across configurations. Avg.\ averages all seven ReVSI tasks, including those not displayed.}
  \label{tab:ablation-cross-view}
\end{table}

\paragraph{Training seed-view budget.}
Tab.~\ref{tab:ablation-cross-view} compares models trained separately with different seed-view limits per instance.
The average improves from 73.1 with one seed view to 76.5 with three, then decreases to 75.0 with four.
The one-to-three-view gains are concentrated in object size and relative distance, which improve by 12.3 and 8.1, respectively, compared with 1.2 and 1.3 for absolute distance and relative direction.
Three views give the best size and relative-distance scores, whereas direction and absolute distance peak at two and four views, respectively.
We therefore use three seed views for the best overall performance among the tested configurations.

\paragraph{Backbone scale.}
Tab.~\ref{tab:model-scale} evaluates \method{} with identifiers ranging from 0.8B to 9B parameters on ReVSI and VSTI-Bench.
Scaling from 0.8B to 4B improves ReVSI from 70.4 to 76.5 and VSTI-Bench from 78.7 to 86.5, whereas further scaling to 9B lowers both averages.
The 9B model's slight gain on ReVSI multiple-choice tasks is offset by reduced numerical performance, while both score groups decline on VSTI-Bench.

The 2B model remains competitive, reaching 74.0 on ReVSI and matching the 9B model's rounded VSTI average of 81.6.
We adopt 4B as the default configuration based on its strongest overall performance on both benchmarks under the tested settings.

\begin{table}[!t]
  \centering
  \small
  \setlength{\abovecaptionskip}{2pt}
  \setlength{\tabcolsep}{1pt}
  \renewcommand{\arraystretch}{1.15}
  \begin{tabularx}{\columnwidth}{@{}l*{6}{>{\centering\arraybackslash}X}@{}}
    \toprule
    & \multicolumn{3}{c}{ReVSI} & \multicolumn{3}{c}{VSTI-Bench} \\
    \cmidrule(lr){2-4}\cmidrule(l){5-7}
    Backbone & Num. & MC & Avg. & Num. & MC & Avg. \\
    \midrule
    0.8B & 69.1 & 72.2 & 70.4 & 77.0 & 79.2 & 78.7 \\
    2B & 72.7 & 75.7 & 74.0 & 78.5 & 82.4 & 81.6 \\
    \rowcolor{table-section}
    \textbf{4B} & \textbf{75.3} & 78.0 & \textbf{76.5} &
    \textbf{79.1} & \textbf{88.7} & \textbf{86.5} \\
    9B & 73.5 & \textbf{78.2} & 75.5 & 76.0 & 83.2 & 81.6 \\
    \bottomrule
  \end{tabularx}
  \caption{\textbf{Effect of backbone scale.}
  Qwen3.5 identifiers of different sizes share downstream perception and computation.}
  \label{tab:model-scale}
\end{table}

\begin{table}[!t]
  \centering
  \small
  \setlength{\abovecaptionskip}{2pt}
  \setlength{\tabcolsep}{3pt}
  \renewcommand{\arraystretch}{1.15}
  \begin{tabularx}{\columnwidth}{@{}%
    >{\raggedright\arraybackslash}p{0.55\columnwidth}%
    *{3}{>{\centering\arraybackslash}X}@{}}
    \toprule
    Identification backend & Num. & MC & Avg. \\
    \midrule
    GroundingPI-4B~\cite{yu2026groundingpi} & 34.7 & 26.8 & 31.3 \\
    Rex-Omni-3B~\cite{jiang2026rexomni} & 57.9 & 48.3 & 53.8 \\
    Grounding DINO Base~\cite{liu2024groundingdino} & 54.1 & 45.4 & 50.4 \\
    WeVisOne-VL-4B~\cite{liang2026wevisone} & 48.2 & 35.1 & 42.6 \\
    \midrule
    \rowcolor{table-section}
    \textbf{\method{}-4B (Ours)} &
    \textbf{75.3} & \textbf{78.0} & \textbf{76.5} \\
    \bottomrule
  \end{tabularx}
  \caption{\textbf{Effect of the identification backend on ReVSI.}
  All backends receive the same 64 candidate frames and retain at most three seed views per instance.
  Each backend supplies frame-box observations to the same frozen
  segmentation, geometry, and spatial-computation pipeline.}
  \label{tab:localization-backends}
\end{table}

\paragraph{Identification backends.}
Tab.~\ref{tab:localization-backends} compares GroundingPI~\cite{yu2026groundingpi},
Rex-Omni~\cite{jiang2026rexomni}, Grounding DINO~\cite{liu2024groundingdino}, and WeVisOne~\cite{liang2026wevisone} with our identifier, keeping downstream perception and computation fixed.
Our identifier exceeds the strongest alternative, Rex-Omni, by 22.7 overall, showing that access to the same geometric pipeline does not ensure comparable spatial performance.

The advantage is larger on multiple-choice tasks than on numerical tasks, at 29.7 and 17.4, respectively, so the difference cannot be explained by numerical precision alone.
These results suggest that image grounding alone is insufficient for spatial computation, which also depends on informative view selection and consistent instance identification.

\subsection{Analysis of Identification and Geometry}
\label{sec:analysis}
\paragraph{Referential consistency and spatial accuracy.}
Fig.~\ref{fig:consistency-score} examines how the referential consistency of VLM-predicted seed boxes relates to ReVSI performance across training checkpoints.
We evaluate consistency on a fixed ReVSI subset containing 64 samples per task.
A reference is deemed consistent only when it yields at least one valid box and each predicted box overlaps the referenced GT instance with an IoU of at least 0.3 in the same frame.
The association extends across object size, absolute distance, and relative direction, with higher referential consistency corresponding to better performance.
Since these tasks rely on different geometric computations but share the same identification stage, this trend suggests that consistent instance identification provides a shared adaptation target.

\begin{figure}[!t]
\captionsetup{skip=0pt}
\centering
\includegraphics[width=0.92\linewidth,trim=0 0 0 5,clip]{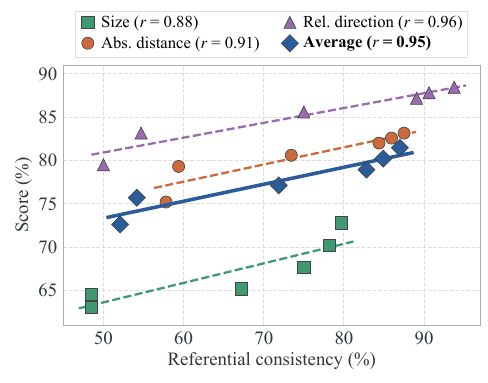}
\caption{\textbf{Referential consistency and spatial accuracy.} Consistency is measured on a fixed ReVSI subset of 64 samples per task, and performance on full ReVSI. Each point denotes a training checkpoint; lines show linear fits with Pearson $r$.}
\label{fig:consistency-score}
\end{figure}

\begin{table}[!t]
  \centering
  \small
  \setlength{\abovecaptionskip}{2pt}
  \setlength{\tabcolsep}{1.5pt}
  \renewcommand{\arraystretch}{1.15}
  \begin{tabular*}{\columnwidth}{@{\extracolsep{\fill}}lcccc@{}}
    \toprule
    Stage & Size & Abs. & Rel. & Macro \\
    \midrule
    Deployed \method{}-4B & 72.8 & 85.4 & 92.0 & 83.4 \\
    \midrule
    + GT object regions & 86.9 & 95.5 & 98.2 & 93.5 \\
    + GT depth \& camera poses & 97.9 & 99.4 & 99.8 & 99.0 \\
    \bottomrule
  \end{tabular*}
  \caption{\textbf{Oracle perception on ReVSI--ARKit.} Evaluation uses 1,538 questions with aligned 3D annotations. Abs./Rel.\ denote absolute distance/relative direction. Macro averages the three tasks.}
  \label{tab:oracle-perception}
\end{table}

\paragraph{Performance ceilings with oracle perception.}
Tab.~\ref{tab:oracle-perception} evaluates size, absolute distance, and relative direction on 1,538 ReVSI-ARKit questions using progressively more accurate geometric evidence.
The GT-region configuration achieves 93.5, increasing to 99.0 with GT depth and camera poses.
Even with GT regions, size estimation remains less accurate than distance and direction prediction and benefits most from replacing estimated depth and poses with GT, indicating its greater sensitivity to geometric quality.
\par\endgroup

\section{Conclusions}
\label{sec:conclusion}
We presented \method{}, a unified framework for spatial understanding built on language-geometry consistency.
By separating instance identification, geometric lifting, and spatial computation, it focuses VLM adaptation on identifying referenced instances for geometric tasks rather than learning separate answer mappings or tool-use policies.
Answers are computed from explicit geometry and remain traceable to their supporting observations, improving interpretability.
The framework supports both a frozen 27B VLM and a compact 4B model adapted with 17K identification and counting examples, with strong results on ReVSI and four additional benchmarks.

\section*{LLM Usage Statement}
OpenAI Codex was used to assist with revising manuscript text, debugging code. GPT-6.1 was used to propose and verify training pseudo-boxes in separate passes, followed by consistency filtering as described in the supplementary material. These tools provided suggestions and draft text, code, and annotations rather than autonomous research decisions. All outputs were reviewed and verified by the authors, who take responsibility for the final manuscript, implementation, and reported results.

\phantomsection
\addcontentsline{toc}{section}{References}
{\fontsize{9}{10.3}\selectfont

}

\clearpage
\makeatletter
\setlength{\@fptop}{0pt}
\setlength{\@dblfptop}{0pt}
\setlength{\@dblfpsep}{2\baselineskip}
\makeatother
\setcounter{topnumber}{99}
\flushbottom
\maketitlesupplementary
\pdfbookmark[1]{Supplementary Material}{supplementary}
\appendix
\noindent This supplementary material is organized as follows.
\begin{itemize}
  \setlength{\itemsep}{1pt}
  \setlength{\parskip}{0pt}
  \setlength{\topsep}{2pt}
  \item Discussion, limitations, and broader impact in Sec.~\ref{sec:supp-discussion}.
  \item Training annotation construction, inference, and task computation in Sec.~\ref{sec:supp-implementation-details}.
  \item Additional analyses of order inconsistency, seed views, mask propagation, failure attribution, and inference efficiency in Sec.~\ref{sec:supp-additional-experiments}.
  \item Detailed results on OST-Bench and OSI-Bench in Sec.~\ref{sec:supp-generalization}.
  \item Qualitative examples and failure cases in Sec.~\ref{sec:supp-qualitative}.
  \item An example prompt and model response in Sec.~\ref{sec:supp-prompts}.
\end{itemize}

\section{Discussion}
\label{sec:supp-discussion}
\label{sec:supp-limitations}

\paragraph{Unifying spatial tasks through instance identification.}
Direct-answer approaches train VLMs to predict different types of answers across spatial tasks, either from large-scale spatial question-answer data~\cite{chen2024spatialvlm,cheng2024spatialrgpt,ray2025sat,zhang2025spar,deng2025internspatial,yang2025vst,cai2026sensenova,yang2025cambrians} or with features from pretrained geometry models~\cite{fan2025vlm3r,wu2025spatialmllm,zheng2025vgllm,zhang2026spatialstack,miao2026geoweaver}, whereas our method concentrates adaptation on identifying the instances required for geometric computation.
With 17K identification and counting examples, the adapted model supports seven ReVSI tasks and transfers to four additional benchmarks without further training.
The gains over answer SFT under the same training budget in Tab.~\ref{tab:ablation-grounding} of the main paper support combining shared instance identification with explicit geometric computation.

\paragraph{Relation to tool-augmented agents.}
Spatial agents~\cite{dai2026sagent,cho2026spatialclaw,gong2026sagent2} and \method{} both use external models to obtain geometric evidence, but assign different responsibilities to the VLM.
Agents use the VLM both to decide which measurements to obtain and to convert them into the final answer, so a correct measurement can still yield a wrong answer if the VLM misinterprets or disregards it~\cite{cho2026spatialclaw,gong2026sagent2}.
To avoid additional errors from VLM-based tool planning and interpretation, \method{} restricts the VLM to predicting frame indices and boxes for the referenced instances, while a fixed pipeline recovers their geometry and computes the answer directly.
This focused role also keeps the identifier effective at small scale, with a 0.8B identifier reaching 70.4 on ReVSI (Tab.~\ref{tab:model-scale} of the main paper), whereas spatial agents rely on 27B-scale or proprietary planners.

\paragraph{Interpretability and error attribution.}
Because every intermediate result, including the selected views, boxes, masks, and lifted point sets, is explicit, errors can be traced to the stage that produced them.
In the 150-case audit in Sec.~\ref{sec:supp-failure-attribution}, segmentation and propagation errors and metric-geometry errors are the two most frequent categories.
The modular design allows these components to be improved or replaced, without retraining the identifier.

\paragraph{Limitations.}
First, \method{} supports predefined spatial tasks, with new tasks requiring an adapter and a computation function.
We will release the code and continue extending the framework to support additional tasks.
Second, since the answer is computed from the identified instances and the estimated geometry, errors in identification, segmentation, or depth estimation propagate to the result.

\paragraph{Broader impact.}
Although our experiments use publicly released benchmarks, deployment may involve videos of private spaces or bystanders and therefore requires appropriate privacy safeguards.
In robotics or assistive systems, spatial measurements should be validated before guiding safety-critical actions, as consistency with estimated geometry does not guarantee physical correctness.

\section{Implementation Details}
\label{sec:supp-implementation-details}

\subsection{Training Annotation Construction}
\label{sec:supp-training-annotations}

This section details the annotation procedure summarized in Sec.~\ref{sec:experiments} of the main paper.
All training scenes come from the official training splits.

\paragraph{Projection-based annotations.}
When calibrated RGB-D observations and 3D instance annotations are available, annotated instances are projected into the video frames.
A projection is retained as a visible observation only if its depth agrees with the observed depth, which excludes instances occluded by foreground surfaces.

\paragraph{Pseudo-label generation and verification.}
For the remaining examples, the pseudo-boxes proposed and verified by GPT-6.1 are further filtered for cross-view consistency with SAM~3.1~\cite{carion2025sam3}.
All observations in a target refer to the same physical instance rather than to arbitrary instances of the same category.

\paragraph{View selection and target construction.}
From the retained observations, views are selected to maximize instance visibility and viewpoint diversity.
Each target comprises observations of a single physical instance, preserving instance identity across views rather than merely category-level correspondence.

\subsection{Inference and Task Computation}
\label{sec:supp-implementation}

This section details the inference pipeline and task-specific computations.

\subsubsection{Shared Inference Pipeline}

\paragraph{Input and instance identification.}
We use the 64 frames specified by the official ReVSI sampling protocol and follow the prescribed visual input budgets for the other benchmarks.
For online benchmarks, the input is restricted to the frames available by the query time.
Task types and object references are read from the benchmark metadata or extracted with task-specific templates.
The frozen Qwen3.8-27B identifier first selects views from eight chronological thumbnail grids and then localizes instances in the selected frames at their original resolution.
The fine-tuned Qwen3.5-4B identifier receives the ordered frames directly.
Both identifiers use greedy decoding and return at most three observations per reference, each consisting of a view index and a box normalized to $[0,1000]$.
An example prompt and response are provided in Sec.~\ref{sec:supp-prompts}.

\paragraph{Segmentation and propagation.}
SAM~3.1~\cite{carion2025sam3} processes the de-duplicated union of seed views and 16 uniformly spaced views from the official 64-frame input.
Each seed box is segmented independently, and the highest-scoring valid seed initializes mask propagation in both temporal directions where available with an output threshold of 0.25.
Direct and propagated masks for each object reference are lifted into a shared 3D coordinate system and merged into an instance point set.

\paragraph{Scene geometry estimation.}
DA3~\cite{lin2025da3} estimates depth, camera intrinsics, and poses jointly from all 64 views using the DA3NESTED-GIANT-LARGE-1.1 model at a processing resolution of 504.
Scene geometry is computed once per scene, independently of the question and selected seed views, without ground-truth geometry. The reconstructed depth and camera poses retain the metric scale predicted by DA3. The door-height prior described below is applied only to the room-area estimate.
The estimated geometry is aligned using the mean camera-up direction and further refined by robust floor-plane fitting when a valid plane is detected.
Masks are mapped to the depth maps using the recorded resizing and cropping transforms.

\paragraph{Instance geometry.}
Instance masks are back-projected into world coordinates using the estimated depth, camera intrinsics, and poses.
The resulting points are filtered to remove invalid depths and near-floor points, then merged across views, voxel-downsampled, and cleaned of spatial outliers.
For position-based tasks, each instance is represented by the coordinate-wise median of its per-view median positions, giving all views equal weight.

\subsubsection{Geometric Task Computation}
\label{sec:supp-task-computation}

\paragraph{Absolute and relative distance.}
The distance between two instances is defined as the minimum Euclidean distance between their cleaned point sets
\begin{equation}
d(\hat P_a,\hat P_b)=
\min_{\mathbf p\in\hat P_a,\mathbf q\in\hat P_b}
\|\mathbf p-\mathbf q\|_2.
\end{equation}
Absolute-distance tasks report this surface separation in meters, while relative-distance tasks compare the distances from the reference instance to each candidate and select the closest or farthest option.

\paragraph{Object size.}
Object size is estimated from a gravity-aligned bounding box fitted to the merged instance point set.
The box combines a robust vertical extent with a minimum-area rectangle in the horizontal plane.
The result is reported in centimeters and rounded to the nearest integer.

\paragraph{Relative direction.}
Relative direction is determined by the signed angle between the observer-to-facing-reference vector $\mathbf u$ and the observer-to-target vector $\mathbf v$, both projected onto the horizontal plane.
\begin{equation}
\theta=\operatorname{atan2}(u_xv_y-u_yv_x,\mathbf u^\top\mathbf v).
\end{equation}
The angle is mapped to the benchmark's directional labels, with positive and negative values indicating left and right.
For ReVSI's three-way questions, $|\theta|\geq135^\circ$ is classified as back, while four-quadrant questions additionally use the dot-product sign to distinguish front from back.
When the question specifies the opposite facing direction, $\mathbf u$ is reversed before computing the angle.

\paragraph{Room area.}
\label{sec:supp-room-calibration}
Room area is estimated from the horizontal footprint of the reconstructed scene.
The scene points are projected onto an occupancy grid, and morphological processing fills gaps and separates regions connected by narrow passages.
The footprint is selected according to whether the question concerns a single room or multiple rooms.
When the same door is observed in at least two consistent views, we apply the conservative scalar correction described in the main paper to the estimated footprint area:
\begin{equation}
A'=A\left[\operatorname{clip}\left(\frac{2.0\,\mathrm{m}}{h},\,0.9,\,1.1\right)\right]^{0.5},
\end{equation}
where $A$ is the footprint area and $h$ is the median estimated door height.

\begin{table*}[!t]
\centering
\small
\setlength{\tabcolsep}{4pt}
\begin{tabular*}{\textwidth}{@{\extracolsep{\fill}}lccccccc@{}}
\toprule
& & \multicolumn{4}{c}{Order inconsistency $\downarrow$} & \multicolumn{2}{c}{GT correctness} \\
\cmidrule(lr){3-6}\cmidrule(l){7-8}
Method & $N$ & 0\% & 1\% & 5\% & 10\% & One correct $\downarrow$ & Accuracy $\uparrow$ \\
\midrule
\multicolumn{8}{l}{\emph{API models}} \\
GPT-6.1 & 100 & 81.0 & 81.0 & 68.0 & 44.0 & 32.0 & 39.0 \\
DeepSeek-Flash & 100 & 90.0 & 90.0 & 85.0 & 68.0 & 25.0 & 19.5 \\
Doubao-Seed-2.1-Pro & 100 & 89.0 & 89.0 & 75.0 & 60.0 & 40.0 & 33.0 \\
Qwen3.8-Flash & 100 & 80.0 & 80.0 & 73.0 & 64.0 & 26.0 & 21.0 \\
Gemini-3.8-Flash & 100 & 80.0 & 80.0 & 76.0 & 71.0 & 8.0 & 7.0 \\
\midrule
\multicolumn{8}{l}{\emph{Spatial VLMs and agent}} \\
Cambrian-S-7B & 100 & 71.0 & 71.0 & 68.0 & 57.0 & 24.0 & 27.0 \\
DK-VLM-8B & 100 & 51.0 & 51.0 & 36.0 & 15.0 & 11.0 & 38.5 \\
Video-ORA-9B & 100 & 63.0 & 63.0 & 43.0 & 27.0 & 21.0 & 27.5 \\
SpatialStack-4B & 100 & 62.0 & 62.0 & 44.0 & 20.0 & 19.0 & 37.5 \\
S-Agent 2.0 & 97 & 82.5 & 69.1 & 47.4 & 34.0 & 19.6 & 36.6 \\
\midrule
\method{} (Ours) & 100 & \textbf{0.0} & \textbf{0.0} & \textbf{0.0} & \textbf{0.0} & \textbf{0.0} & \textbf{66.0} \\
\bottomrule
\end{tabular*}
\caption{\textbf{Object-order inconsistency on absolute distance (\%).}
$N$ counts complete pairs.
Order inconsistency is reported at the indicated relative tolerances between paired predictions.
One correct is the fraction of pairs with exactly one correct answer, corresponding to the red portions of Fig.~\ref{fig:comparison}(c) in the main paper.
Accuracy is computed over individual answers, and both correctness metrics use a 10\% relative-error threshold against GT.}
\label{tab:supp-symmetry-tolerance}
\end{table*}

\paragraph{Route planning.}
A template parser extracts the start, initial facing reference, ordered landmarks, destination, and required turns from the question.
The identifier jointly localizes the referenced landmarks using the full question and 64 input views, followed by mask propagation and 3D reconstruction.
The resulting geometry defines a bird's-eye-view traversability map, with landmarks mapped to nearby free-space locations.
The planner connects these locations in order using unobstructed straight segments or A* search.
Path directions and the initial heading define a turn sequence matched to answer options by directional labels and angular agreement.
The VLM only identifies landmarks, without path generation or answer prediction.

\paragraph{Counting.}
Given the 64 input frames, the VLM predicts the number of instances of the requested category together with supporting view indices.
The model predicts the count directly, using view indices only for auxiliary supervision.

\subsubsection{Cross-Benchmark Execution}

\paragraph{Motion tasks.}
For OST-Bench, changes in camera position and orientation are computed from the net displacement and relative yaw between the corresponding endpoint poses.
For OSI-Bench, trajectory length is computed by accumulating filtered horizontal camera displacements, while trajectory direction is determined from the relative yaw between the endpoint poses.
Object displacement and speed are computed separately from identity-consistent object tracks over the specified time interval.

\paragraph{Caching and causality.}
For offline ReVSI evaluation, DA3 reconstructions are reused across questions from the same scene when the cached frame indices match the input, while SAM outputs remain specific to each question and object reference.
For online evaluation, OST-Bench reconstructs only the observations available through the current turn and maintains a separate cache for each scene-turn pair.
OVO-S-Bench uses up to 128 frames sampled from the video prefix ending at the query time, with a separate cache for each query.
For this streaming benchmark, masks are propagated with the SAM~2 video predictor~\cite{ravi2025sam2}, while identification, geometry estimation, and task functions are identical to those on the other benchmarks.
Both online protocols restrict inference and cached evidence to observations available at the current query time.

\section{Additional Experiments}
\label{sec:supp-additional-experiments}

\subsection{Object-Order Inconsistency}
\label{sec:supp-consistency}
We extend the evaluation in Fig.~\ref{fig:comparison}(c) of the main paper with four additional API models and SpatialStack-4B.

\paragraph{Evaluation setup.}
We construct 100 question pairs from a source-balanced ReVSI subset by swapping the object descriptions.
Each variant is evaluated independently using the same 64 input frames.

\paragraph{Metrics.}
Order inconsistency is the fraction of question pairs whose answers change after swapping the two objects, as in Fig.~\ref{fig:comparison}(c) of the main paper.
For predictions $a_i$ and $b_i$ under the two object orders, the relative gap is
\begin{equation}
\Delta_i=\frac{|a_i-b_i|}{\max(|a_i|,|b_i|)}.
\end{equation}
The 0\% column corresponds to the main-paper measure, while the 1\%, 5\%, and 10\% columns count pairs whose relative gap exceeds the specified tolerance.
One correct is the fraction of pairs with exactly one correct answer, corresponding to the red portions in Fig.~\ref{fig:comparison}(c).
Accuracy is the fraction of correct individual answers.
For both correctness metrics, an answer is correct when its relative error against the GT distance is at most 10\%, independently of the tolerance used to measure order inconsistency.

\paragraph{Results.}
As shown in Tab.~\ref{tab:supp-symmetry-tolerance}, all evaluated closed-source APIs change their answers on at least 80\% of question pairs after the object descriptions are swapped.
Substantial inconsistency persists even at a 10\% relative tolerance and also occurs in spatially specialized models and agents.
For some pairs, only one ordering yields a correct answer, showing that order sensitivity affects both predicted distances and correctness.
In contrast, \method{} produces identical answers for every pair and achieves the highest accuracy of 66.0\%.

\subsection{Seed Views and Mask Propagation}
\label{sec:supp-seed-propagation}
Tab.~\ref{tab:supp-seed-propagation} evaluates the individual and combined effects of the seed-view budget and mask propagation at inference time, using the same default 4B checkpoint.
Increasing the seed-view budget from one to three improves object-size estimation both with and without mask propagation, highlighting the benefit of complementary views.
With three seed views, mask propagation further improves object-size and relative-distance performance, yielding the highest average score of 79.6 across the three tasks.
Absolute distance achieves its highest score with one seed view and no propagation.

\begin{table}[!t]
\centering
\small
\setlength{\tabcolsep}{2pt}
\begin{tabular*}{\columnwidth}{@{\extracolsep{\fill}}cccccc@{}}
\toprule
Seeds & Prop. & Abs. Dist. & Obj. Size & Rel. Dist. & Avg. \\
\midrule
1 & No  & \textbf{85.0} & 55.0 & 79.9 & 73.3 \\
3 & No  & 83.8 & \underline{66.8} & \underline{80.8} & \underline{77.2} \\
1 & Yes & \underline{84.5} & 60.5 & 79.7 & 74.9 \\
3 & Yes & 83.1 & \textbf{72.8} & \textbf{83.0} & \textbf{79.6} \\
\bottomrule
\end{tabular*}
\caption{\textbf{Seed-view and mask-propagation ablation.}
Prop.\ denotes mask propagation, and Avg.\ is the mean of the three displayed task scores.
Bold and underlined values mark the best and second-best results, respectively.}
\label{tab:supp-seed-propagation}
\end{table}

\subsection{Failure Attribution}
\label{sec:supp-failure-attribution}

\paragraph{Failure definition.}
We identify 663 failed predictions on the 1,538-question ReVSI-ARKit subset covering object size, absolute distance, and relative direction.
For numerical tasks, failure is defined as a per-question MRA score below 1 under the benchmark's ten-threshold scoring rule
\begin{equation}
\resizebox{0.86\columnwidth}{!}{$\displaystyle
\operatorname{MRA}(\hat y,y)
=
\frac{1}{10}
\sum_{\tau\in\{0.50,0.55,\ldots,0.95\}}
\mathbf{1}\left[
\frac{|\hat y-y|}{y}\leq 1-\tau
\right].
$}
\end{equation}
For positive targets, this corresponds to a relative error greater than 5\%, with missing answers assigned zero.
Relative-direction failures are incorrect option predictions.

\paragraph{Audit protocol.}
We inspect 150 cases selected by task, preliminary error category, and score severity, with at most two cases per scene.
The audit includes 65 of 269 absolute-distance failures, 70 of 354 object-size failures, and 15 of 40 relative-direction failures.
Each case is assigned to the earliest supported source of error through comparisons between oracle configurations and inspection of the predicted boxes, masks, and reconstructed geometry.

\begin{table}[t]
\centering
\small
\setlength{\tabcolsep}{5pt}
\begin{tabularx}{\columnwidth}{@{}Xr@{}}
\toprule
Error category & Audited cases \\
\midrule
Instance identification & 24 \\
Segmentation and propagation & 42 \\
Metric geometry estimation & 36 \\
Insufficient observation coverage & 27 \\
Task computation and post-processing & 21 \\
\midrule
Total & 150 \\
\bottomrule
\end{tabularx}
\caption{\textbf{Failure attribution on ReVSI-ARKit.}
Counts describe the 150-case stratified audit sample.}
\label{tab:failure-attribution}
\end{table}

\paragraph{Results.}
As shown in Tab.~\ref{tab:failure-attribution}, segmentation and propagation errors are the most frequent source of failure, followed by geometry estimation errors.
Insufficient observation coverage is also more common than instance-identification errors, highlighting the importance of both reliable geometric recovery and adequate visual coverage.

\begin{table*}[!t]
\centering
\small
\setlength{\tabcolsep}{3pt}
\begin{tabular*}{\textwidth}{@{\extracolsep{\fill}}lccrrrr@{}}
\toprule
Method & \shortstack{Params\\(VLM\,/\,total)} & GPUs & \shortstack{Latency\\(s/q)} & GPU-s/q & \shortstack{Peak memory\\(GiB/GPU)} & Score \\
\midrule
\multicolumn{7}{l}{\emph{Direct answering}} \\
Qwen3.5-4B~\cite{qwen2026qwen35} & 4B / 4.5B & 1 & 7.0 & 7.0 & 71.9 & 48.5 \\
Cambrian-S-7B~\cite{yang2025cambrians} & 7B / 8.0B & 1 & 15.1 & 15.1 & 85.1 & 41.1 \\
\midrule
\multicolumn{7}{l}{\emph{\method{}}} \\
\method{} (27B, training-free) & 27B / 29.9B & 3 & 25.7 & 77.2 & 89.3 & 80.3 \\
\method{}-4B (scene-cold) & 4B / 7.1B & 3 & 18.4 & 55.0 & 88.9 & 77.2 \\
\method{}-4B (scene-cached) & 4B / 7.1B & 3 & 16.2 & 48.5 & 89.0 & 77.2 \\
\bottomrule
\end{tabular*}
\caption{\textbf{Inference efficiency on ReVSI-120.}
Latency is the mean wall-clock time per question through answer parsing.
GPU-s/q is the GPU count multiplied by unrounded latency.
Peak memory is measured on the most loaded device, and total parameters include all neural modules.
Score averages the six task families.}
\label{tab:supp-efficiency-compare}
\end{table*}

\begin{table*}[!t]
\centering
\small
\setlength{\tabcolsep}{1.6pt}
\begin{tabular*}{\textwidth}{@{\extracolsep{\fill}}lrrrrrr@{}}
\toprule
Task & VLM & Prep & SAM & DA3 & Post & Total \\
\midrule
Abs.\ distance & 8.2 & 0.1 & 4.3 & 8.1 & 0.6 & 13.1 \\
Rel.\ distance & 19.3 & 2.1 & 10.9 & 8.4 & 0.7 & 33.0 \\
Rel.\ direction & 15.1 & 1.9 & 6.9 & 8.5 & 0.5 & 24.5 \\
Object size & 10.4 & 2.0 & 2.6 & 8.8 & 0.5 & 15.5 \\
Object count & 12.9 & - & - & - & - & 12.9 \\
Room size & 9.1 & 0.1 & 2.6 & 10.2 & 0.8 & 12.6 \\
Route planning$^\dagger$ & 11.5 & 0.4 & 23.1 & 10.0 & 1.6 & 36.7 \\
\midrule
Average & 12.4 & 0.9 & 7.2 & 7.7 & 0.7 & 21.2 \\
\bottomrule
\end{tabular*}
\caption{\textbf{Stage-wise processing time of \method{}-4B} in seconds per question on ReVSI-140, with 20 questions per task.
Prep and Post denote input preparation and geometric/task computation, respectively.
Total accounts for parallel execution and is measured for absolute distance and counting, and estimated from stage timings for the remaining tasks.
Dashes indicate unused stages and count as zero in the average.
$^\dagger$Includes fresh DA3 reconstruction overlapped with other stages.}
\label{tab:supp-efficiency-stages}
\end{table*}

\begin{table*}[p]
  \centering
  \scriptsize
  \renewcommand{\arraystretch}{0.88}
  \resizebox{\textwidth}{!}{%
      \begin{tabular}{lr*{15}{r}}
        \toprule
        & & \multicolumn{4}{c}{Agent State} & \multicolumn{5}{c}{Agent Visible Info} & \multicolumn{6}{c}{Agent-Object Spatial Relationship} \\
        \cmidrule(lr){3-6}\cmidrule(lr){7-11}\cmidrule(l){12-17}
        & & \multicolumn{2}{c}{Position} & \multicolumn{2}{c}{Orientation} & \multicolumn{2}{c}{Existence} & Quantity & Diversity & Order & \multicolumn{3}{c}{Direction} & \multicolumn{3}{c}{Distance} \\
        Method & Overall & Jud. & Est. & Jud. & Est. & Jud. & Temp. & Cnt. & Jud. & Jud. & Jud. & Temp. & Est. & Jud. & Temp. & Est. \\
        \midrule
        \multicolumn{17}{l}{\emph{Reference anchors}} \\
        Chance level & 35.7 & 50.0 & 37.8 & 50.0 & 39.3 & 50.0 & 29.1 & 25.0 & 33.0 & 25.0 & 36.0 & 33.2 & 47.6 & 36.0 & 31.2 & 30.3 \\
        Human & 84.1 & 93.2 & 58.9 & 92.8 & 54.4 & 95.7 & 94.7 & 91.3 & 94.4 & 90.9 & 90.5 & 93.3 & 54.3 & 93.4 & 94.5 & 60.1 \\
        \midrule
        \multicolumn{17}{l}{\emph{Proprietary VLMs}} \\
        Claude-3.5-Sonnet~\cite{anthropic2024claude35} & 47.8 & \underline{65.1} & 36.2 & 50.6 & 30.3 & 85.8 & 67.0 & 57.9 & 57.1 & 60.0 & 39.2 & 18.3 & 21.9 & 43.8 & \underline{54.9} & 19.0 \\
        Gemini-2.0-Flash~\cite{google2024gemini20} & 49.5 & 59.7 & 27.3 & 56.7 & 36.5 & 89.6 & 70.8 & 59.4 & 78.7 & 55.6 & 42.0 & 17.8 & 21.5 & 45.5 & 48.9 & 27.1 \\
        Gemini-2.0-Flash (Thinking)~\cite{google2025geminithinking} & 54.3 & 57.4 & \underline{36.3} & \underline{61.1} & 33.4 & 88.1 & 74.8 & 61.9 & 63.6 & \textbf{73.1} & 50.9 & \underline{51.7} & 23.3 & \underline{51.1} & \textbf{56.8} & 22.7 \\
        GPT-4o~\cite{openai2024gpt4o} & 48.7 & 55.6 & 20.5 & 45.6 & 33.6 & 90.6 & \underline{75.6} & 59.8 & 78.2 & 59.6 & 46.1 & 19.5 & 21.4 & 43.1 & 50.6 & 20.4 \\
        GPT-4.1~\cite{openai2025gpt41} & 53.4 & 64.2 & 30.7 & 60.8 & 33.2 & \underline{90.8} & \textbf{78.0} & 60.6 & \textbf{82.1} & \underline{70.8} & \underline{51.5} & 23.4 & 28.6 & 44.9 & 53.6 & 23.9 \\
        \midrule
        \multicolumn{17}{l}{\emph{Open-weight VLMs}} \\
        InternVL-2.5-8B~\cite{chen2024internvl25} & 44.6 & 51.7 & 26.1 & 49.4 & 40.4 & 86.3 & 51.3 & 56.4 & 60.7 & 38.4 & 37.2 & 33.8 & 22.8 & 43.0 & 42.9 & 27.9 \\
        InternVL-2.5-38B~\cite{chen2024internvl25} & 50.8 & 56.7 & 31.8 & 54.6 & 38.4 & \textbf{91.7} & 74.7 & 61.1 & \underline{79.8} & 62.1 & 42.1 & 20.6 & 27.7 & 42.7 & 42.5 & 28.1 \\
        InternVL-2.5-78B~\cite{chen2024internvl25} & 51.1 & 60.8 & 34.4 & 49.9 & 40.7 & 90.7 & 74.4 & \underline{65.9} & 77.9 & 61.2 & 43.4 & 22.4 & 17.8 & 46.7 & 44.4 & 22.9 \\
        QwenVL-2.5-7B~\cite{bai2025qwen25vl} & 41.2 & 49.8 & 19.3 & 51.8 & 40.8 & 78.6 & 37.3 & 62.1 & 56.3 & 28.5 & 41.0 & 28.9 & 12.2 & 44.9 & 43.6 & 18.6 \\
        QwenVL-2.5-32B~\cite{bai2025qwen25vl} & 46.9 & 51.0 & 31.1 & 53.5 & 39.4 & 85.3 & 64.8 & 59.2 & 73.4 & 41.8 & 39.5 & 24.9 & 25.7 & 43.6 & 39.1 & 20.3 \\
        QwenVL-2.5-72B~\cite{bai2025qwen25vl} & 45.6 & 57.0 & 27.6 & 52.2 & 37.1 & 86.1 & 64.5 & 61.5 & 75.7 & 34.5 & 41.4 & 21.1 & 8.2 & 44.5 & 39.3 & 18.7 \\
        LLaVA-Video-7B~\cite{zhang2024llavavideo} & 39.3 & 50.4 & 25.4 & 46.1 & 12.1 & 90.4 & 32.3 & 63.1 & 66.5 & 39.3 & 35.4 & 27.3 & 16.2 & 41.3 & 41.8 & 10.8 \\
        LLaVA-Video-72B~\cite{zhang2024llavavideo} & 43.2 & 51.0 & 18.0 & 49.2 & \underline{41.6} & 88.0 & 38.8 & 51.0 & 70.9 & 53.7 & 35.5 & 27.7 & 30.9 & 43.8 & 46.2 & 26.3 \\
        LLaVA-OneVision-7B~\cite{li2024llavaonevision} & 40.4 & 53.8 & 11.6 & 51.2 & 7.7 & 90.0 & 34.8 & \textbf{66.9} & 51.1 & 33.4 & 35.7 & 27.0 & \underline{38.1} & 43.5 & 35.6 & 21.9 \\
        LLaVA-OneVision-72B~\cite{li2024llavaonevision} & 43.4 & 53.8 & 13.9 & 51.6 & 36.2 & 89.0 & 41.8 & 45.8 & 74.8 & 56.6 & 37.8 & 28.9 & 27.3 & 48.2 & 47.0 & \underline{28.2} \\
        \midrule
        \multicolumn{17}{l}{\emph{Spatially specialized and OST-Bench-tuned models}} \\
        Spatial-MLLM~\cite{wu2025spatialmllm} & 26.8 & - & - & - & - & - & - & - & - & - & - & - & - & - & - & - \\
        LLaVA-3D~\cite{zhu2025llava3d} & 30.1 & - & - & - & - & - & - & - & - & - & - & - & - & - & - & - \\
        VLM-3R~\cite{fan2025vlm3r} & 42.9 & - & - & - & - & - & - & - & - & - & - & - & - & - & - & - \\
        QwenVL2.5-7B (OST-Bench FT)~\cite{bai2025qwen25vl,lin2025ostbench} & 54.0 & - & - & - & - & - & - & - & - & - & - & - & - & - & - & - \\
        SPARGen-7B~\cite{quan2026spargen} & 56.0 & - & - & - & - & - & - & - & - & - & - & - & - & - & - & - \\
        InternVL2.5-8B (OST-Bench FT)~\cite{chen2024internvl25,lin2025ostbench} & 57.4 & - & - & - & - & - & - & - & - & - & - & - & - & - & - & - \\
        InternVL2.5-38B (OST-Bench FT)~\cite{chen2024internvl25,lin2025ostbench} & \underline{60.2} & - & - & - & - & - & - & - & - & - & - & - & - & - & - & - \\
        \midrule
        \textbf{\method{}-4B} & \textbf{65.4} & \textbf{97.8} & \textbf{90.4} & \textbf{97.9} & \textbf{83.9} & 61.5 & 46.4 & 48.9 & 45.3 & 32.1 & \textbf{84.6} & \textbf{67.3} & \textbf{70.2} & \textbf{63.2} & 49.7 & \textbf{59.5} \\
        \bottomrule
    \end{tabular}%
  }
  \caption{\textbf{OST-Bench results by task.}
  Full-set results cover 1,386 scenes, 10,165 turns, and 9,528 questions.
  Bold and underlined values mark the best and second-best results among models, respectively, excluding the reference anchors.
  Dashes denote breakdowns not reported by the original papers.}
  \label{tab:performance-ost}
  \label{tab:supp-ost-breakdown}
\end{table*}

\begin{table*}[p]
  \centering
  \scriptsize
  \renewcommand{\arraystretch}{0.88}
  \setlength{\tabcolsep}{2.4pt}
  \begin{threeparttable}
    \begin{tabular*}{\textwidth}{@{\extracolsep{\fill}}lrrrrrrrrrr}
      \toprule
      Method & Avg. & \multicolumn{3}{c}{Relational} & \multicolumn{3}{c}{Static Metric} & \multicolumn{3}{c}{Dynamic Metric} \\
      \cmidrule(lr){3-5}\cmidrule(lr){6-8}\cmidrule(l){9-11}
      & & Rel. Dist. & Rel. Dir. & Qual. EM & Obj. Loc. & Abs. Dist. & Depth Cnt. & Abs. Displ. & Abs. Speed & Quant. EM \\
      \midrule
      \multicolumn{11}{l}{\emph{Proprietary models}} \\
      Gemini-2.5-Pro~\cite{comanici2025gemini25} & 37.2 & \underline{50.0} & 28.1 & 52.5 & 37.4 & \underline{28.1} & 37.9 & 26.8 & 31.1 & 40.8 \\
      Gemini-2.5-Flash~\cite{comanici2025gemini25} & 19.5 & 17.9 & 2.8 & 50.6 & 22.7 & 16.1 & 26.8 & 8.1 & 6.8 & 20.0 \\
      GPT-5~\cite{openai2025gpt5} & 29.7 & 34.4 & 33.1 & 49.5 & 32.5 & 23.7 & 20.9 & 10.5 & 33.8 & 30.6 \\
      GPT-4o~\cite{openai2024gpt4o} & 25.9 & 30.8 & 29.1 & 42.2 & 22.9 & 27.0 & 21.6 & 17.5 & 15.5 & 28.8 \\
      Claude-3.7-Sonnet~\cite{anthropic2025claude37} & 26.5 & 38.9 & 32.8 & 47.6 & 31.3 & 22.4 & 31.5 & 5.2 & 30.1 & 5.0 \\
      Doubao-Seed-1.6V~\cite{bytedance2025seed16} & 27.3 & 35.9 & 24.1 & 44.0 & 16.6 & 18.9 & 38.7 & 25.7 & 31.8 & 9.2 \\
      \midrule
      \multicolumn{11}{l}{\emph{Open-weight models}} \\
      InternVL2-8B~\cite{chen2024internvl25} & 24.5 & 35.1 & 31.7 & 40.8 & 21.8 & 17.8 & 39.7 & 15.0 & 17.8 & 3.8 \\
      InternVL2-40B~\cite{chen2024internvl25} & 22.9 & 36.7 & 21.0 & 41.9 & 21.1 & 19.2 & 33.0 & 10.0 & 22.0 & 1.7 \\
      InternVL3.5-2B~\cite{wang2025internvl35} & 21.7 & 34.8 & 32.1 & 40.1 & 3.8 & 2.7 & 40.8 & 11.5 & 16.6 & 17.0 \\
      InternVL3.5-4B~\cite{wang2025internvl35} & 23.7 & 37.6 & 32.8 & 44.8 & 4.6 & 6.7 & 40.7 & 15.6 & 23.4 & 10.7 \\
      InternVL3.5-8B~\cite{wang2025internvl35} & 28.5 & 37.6 & 33.6 & 47.3 & 12.2 & 13.2 & 42.3 & 20.3 & 30.2 & 21.5 \\
      InternVL3.5-14B~\cite{wang2025internvl35} & 28.5 & 40.3 & 33.9 & 47.1 & 15.5 & 15.6 & \textbf{42.8} & 21.8 & 32.1 & 9.0 \\
      InternVL3.5-38B~\cite{wang2025internvl35} & 26.9 & 40.2 & 34.0 & 45.3 & 11.6 & 7.7 & \underline{42.7} & 20.3 & 31.4 & 11.1 \\
      Qwen2.5-VL-32B-Instruct~\cite{bai2025qwen25vl} & 30.0 & 41.7 & 32.7 & 44.4 & 23.9 & 24.0 & 27.7 & 16.7 & 32.8 & 27.3 \\
      Qwen2.5-VL-72B-Instruct~\cite{bai2025qwen25vl} & 26.5 & 38.5 & 20.1 & 46.5 & 27.7 & 26.0 & 29.4 & 9.4 & 29.7 & 9.8 \\
      Qwen3-VL-2B-Instruct~\cite{bai2025qwen3vl} & 18.4 & 33.7 & 32.4 & 37.5 & 2.2 & 4.2 & 22.4 & 6.6 & 19.0 & 12.5 \\
      Qwen3-VL-4B-Instruct~\cite{bai2025qwen3vl} & 21.1 & 34.8 & 23.7 & 46.4 & 3.9 & 6.9 & 24.1 & 13.6 & 20.4 & 17.5 \\
      Qwen3-VL-8B-Instruct~\cite{bai2025qwen3vl} & 31.2 & 38.3 & 31.2 & 49.3 & 21.0 & 15.1 & 33.3 & 21.3 & 34.3 & 37.8 \\
      Qwen3-VL-32B-Instruct~\cite{bai2025qwen3vl} & 32.2 & 41.9 & 28.8 & 47.1 & 25.3 & 11.5 & 30.2 & 18.6 & \underline{36.8} & \underline{49.2} \\
      LLaVA-OneVision-0.5B~\cite{li2024llavaonevision} & 19.6 & 27.9 & 23.8 & 40.8 & 13.5 & 13.1 & 19.9 & 10.3 & 13.6 & 15.7 \\
      LLaVA-OneVision-7B~\cite{li2024llavaonevision} & 25.7 & 35.1 & 32.7 & 40.8 & 16.1 & 25.5 & 25.6 & 16.8 & 28.3 & 13.4 \\
      LLaVA-OneVision-72B~\cite{li2024llavaonevision} & 26.9 & 38.6 & 32.2 & 41.7 & 19.6 & 18.3 & 35.3 & 19.2 & 23.0 & 16.6 \\
      LLaVA-Video-Qwen2-7B~\cite{zhang2024llavavideo} & 22.9 & 37.1 & 31.2 & 40.9 & 17.6 & 22.1 & 18.2 & 17.5 & 19.0 & 5.7 \\
      LLaVA-Video-Qwen2-72B~\cite{zhang2024llavavideo} & 28.3 & 39.8 & 31.1 & 42.2 & 23.5 & 18.0 & 34.2 & 20.7 & 29.9 & 17.0 \\
      Ovis2-4B~\cite{lu2024ovis} & 25.9 & 34.6 & 30.3 & 40.1 & 16.1 & 18.6 & 36.8 & 17.7 & 22.6 & 18.7 \\
      Ovis2-16B~\cite{lu2024ovis} & 28.1 & 37.0 & \underline{35.8} & 42.0 & 20.0 & 6.2 & 41.7 & 21.7 & 23.3 & 28.2 \\
      Ovis2-34B~\cite{lu2024ovis} & 26.8 & 37.3 & 35.5 & 40.8 & 19.1 & 13.1 & 37.5 & 18.7 & 27.4 & 15.5 \\
      \midrule
      \multicolumn{11}{l}{\emph{Spatially adapted models}} \\
      Spatial-MLLM-4B~\cite{wu2025spatialmllm} & 31.3 & 36.0 & 25.0 & 41.5 & 41.5 & 17.3 & 38.3 & 23.0 & 28.4 & 30.3 \\
      VLM-3R-7B~\cite{fan2025vlm3r} & \underline{40.3} & \textbf{57.0} & \textbf{43.6} & \underline{52.3} & \underline{44.6} & 24.6 & 42.0 & \textbf{34.2} & \textbf{38.5} & 26.2 \\
      \midrule
      \textbf{\method{}-4B} & \textbf{42.0} & 44.2 & 23.8 & \textbf{61.4} & \textbf{59.8} & \textbf{30.4} & 41.2 & \underline{27.2} & 31.2 & \textbf{54.2} \\
      \bottomrule
    \end{tabular*}
    \caption{\textbf{OSI-Bench results by task.}
    Relational tasks use accuracy, and static and dynamic metric tasks use MRA.
    The average weights all 8,766 questions equally.
    Bold and underlined values mark the best and second-best results, respectively.}
    \label{tab:performance-osi}
  \end{threeparttable}
\end{table*}

\subsection{Inference Efficiency}
\label{sec:supp-efficiency}

\paragraph{Evaluation setup.}
All runs use 64 input frames, batch size 1, and warmed models on NVIDIA H20 96\,GB GPUs, excluding service startup.
End-to-end comparisons use ReVSI-120, with 20 questions from each of six task families across 111 scenes, while stage-wise profiling uses ReVSI-140 to additionally include route planning across 124 scenes.
Scene-cold evaluation reconstructs geometry for each question, whereas scene-cached evaluation reuses precomputed scene geometry.

\paragraph{End-to-end efficiency.}
As shown in Tab.~\ref{tab:supp-efficiency-compare}, \method{}-4B achieves a score of 77.2 compared with 48.5 for direct Qwen3.5-4B answering, with respective latencies of 18.4 and 7.0\,s per question.
Reusing scene geometry reduces latency to 16.2\,s while maintaining the same score of 77.2.
The training-free 27B configuration achieves the highest score of 80.3 at 25.7\,s per question.

\paragraph{Stage-wise computation and parallelism.}
As shown in Tab.~\ref{tab:supp-efficiency-stages}, instance identification dominates processing time in most tasks, while segmentation and mask propagation are the main cost in route planning.
Two VLM/SAM workers process instance observations in parallel, with DA3 running concurrently on a third GPU.
On 20 absolute-distance questions from distinct scenes, this execution scheme reduces latency from 33.4 to 13.1\,s per question, achieving a $2.5\times$ speedup over sequential execution with unchanged view selections, boxes, and task scores.

\section{Detailed Benchmark Results}
\label{sec:supp-generalization}

This section provides per-task results for the additional benchmarks summarized in the main paper.
Dashes denote breakdowns that are not reported by the original papers.

\paragraph{OST-Bench.}
Tab.~\ref{tab:performance-ost} reports results on all 9,528 questions from 1,386 scenes under the official online protocol.
Evaluation uses only observations available at each query time, and the overall score follows the benchmark's hierarchical aggregation.
\method{}-4B achieves the highest overall score, with the largest gains on agent-state tasks involving camera position and orientation.

\begingroup
\clubpenalty=10000
\paragraph{OSI-Bench.}
We evaluate \method{}-4B on all 8,766 questions from 997 videos using 32 uniformly sampled frames per video.
The overall score weights category scores by their question counts, using accuracy for multiple-choice tasks and MRA for numerical tasks.
As shown in Tab.~\ref{tab:performance-osi}, the largest gains are observed in object localization and qualitative episodic memory.
\par\endgroup

\balance
\section{Qualitative Examples}
\label{sec:supp-qualitative}

\begin{figure*}[p]
\centering
\includegraphics[width=0.9\textwidth]{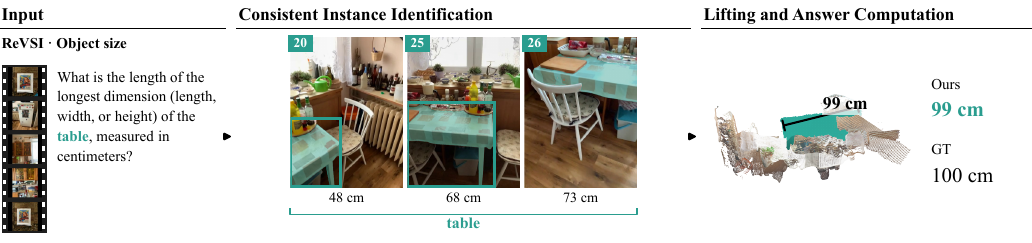}\\[2pt]
\includegraphics[width=0.9\textwidth]{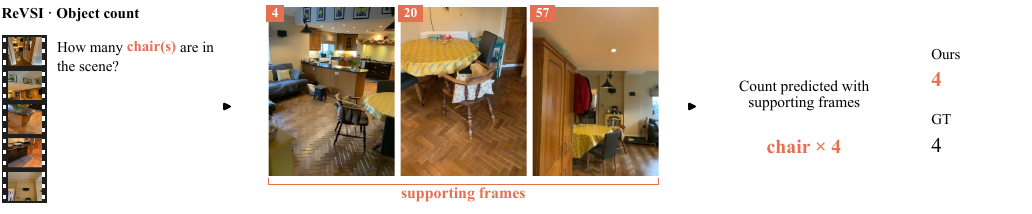}\\[2pt]
\includegraphics[width=0.9\textwidth]{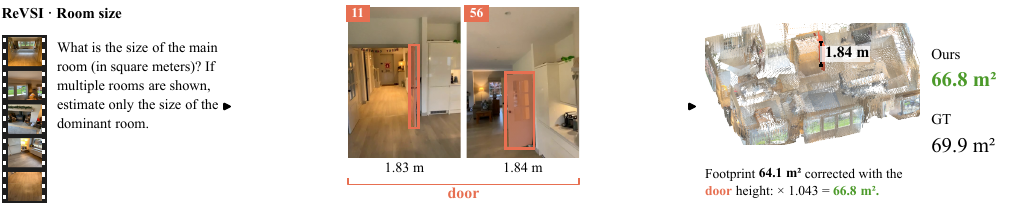}\\[2pt]
\includegraphics[width=0.9\textwidth,trim=0 0 0 14.4,clip]{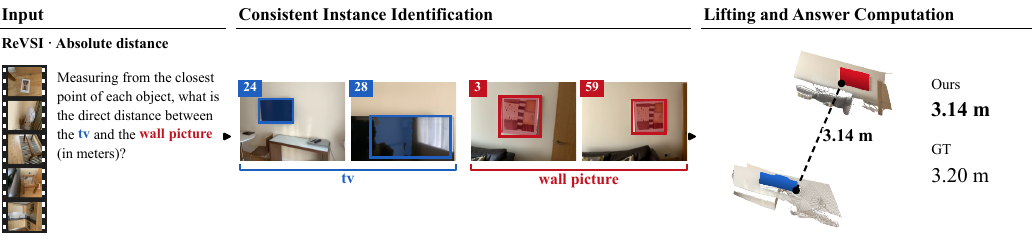}\\[2pt]
\includegraphics[width=0.9\textwidth]{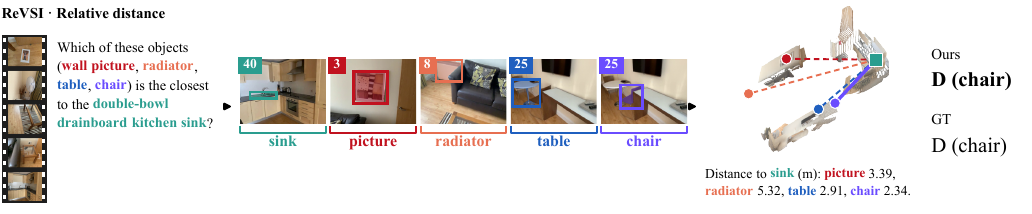}\\[2pt]
\includegraphics[width=0.9\textwidth]{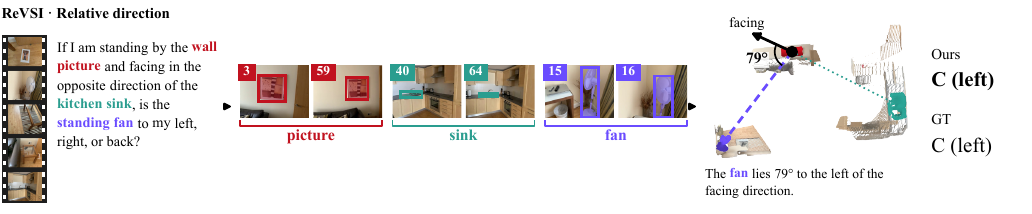}\\[2pt]
\caption{\textbf{Qualitative examples on ReVSI.}
Rows show object size, counting, room size, absolute distance, relative distance, and relative direction, from top to bottom.
Markers indicate instance centers, while distance labels measure surface separation.}
\label{fig:supp-demo-revsi}
\end{figure*}

\begin{figure*}[p]
\centering
\includegraphics[width=\textwidth]{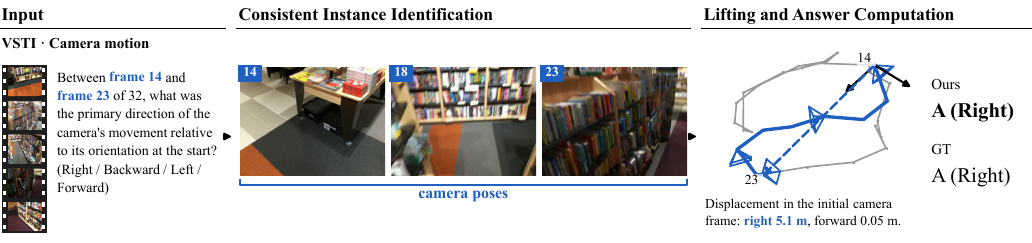}\\[12pt]
\includegraphics[width=\textwidth]{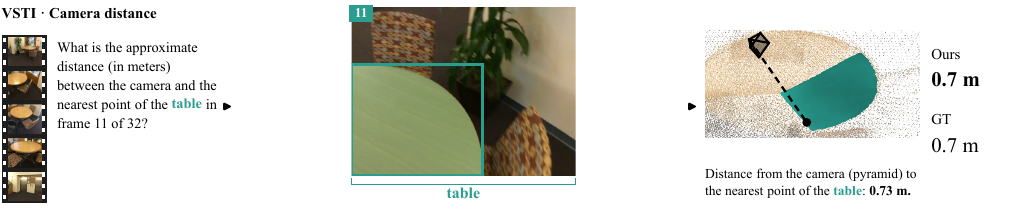}\\[12pt]
\includegraphics[width=\textwidth]{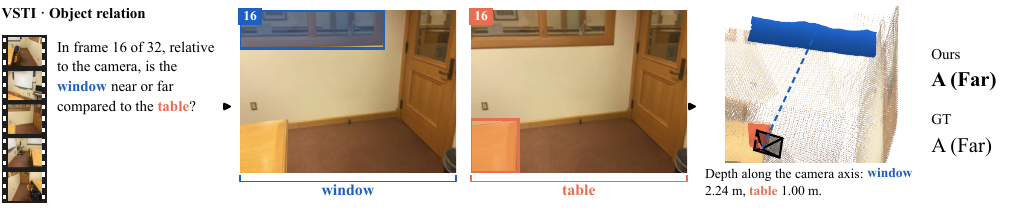}\\[12pt]
\includegraphics[width=\textwidth]{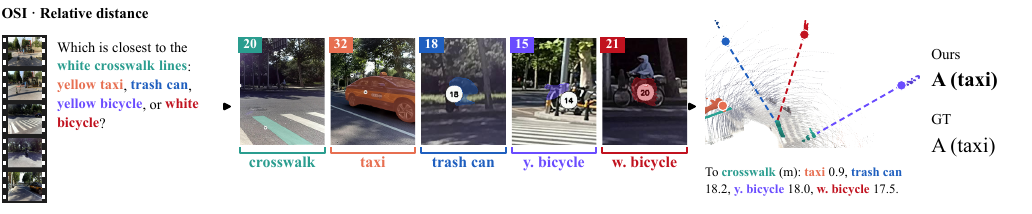}\\[12pt]
\includegraphics[width=\textwidth]{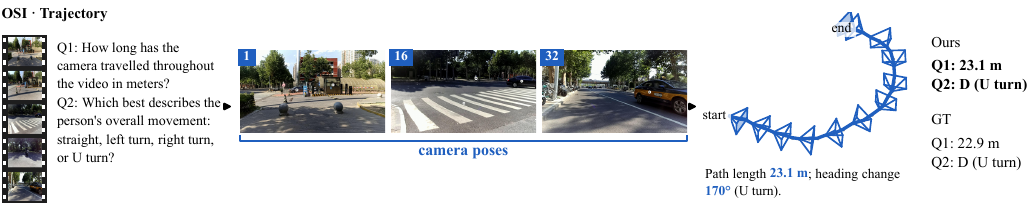}\\[3pt]
\caption{\textbf{Qualitative examples on VSTI-Bench and OSI-Bench.}
Pyramids indicate camera poses, and highlighted trajectory segments identify the queried intervals.}
\label{fig:supp-demo-vsti-osi}
\end{figure*}

\begin{figure*}[p]
\centering
\includegraphics[width=\textwidth]{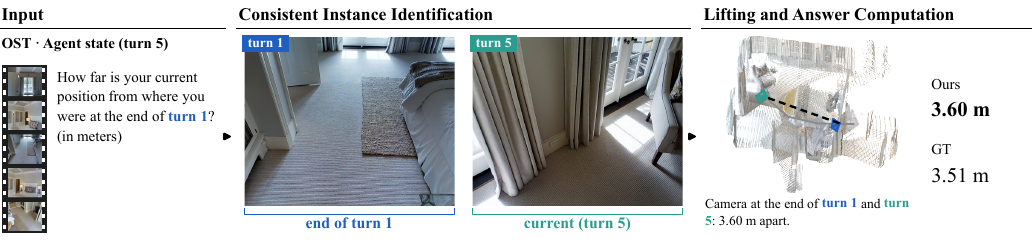}\\[12pt]
\includegraphics[width=\textwidth]{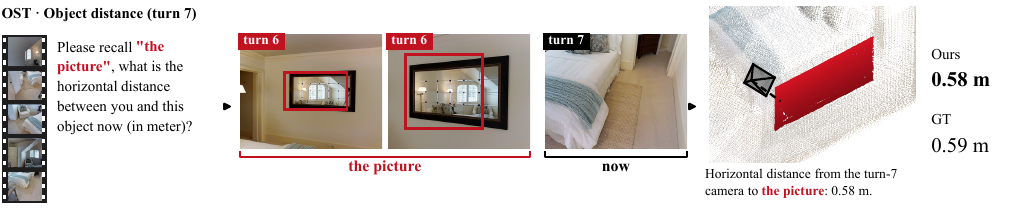}\\[12pt]
\includegraphics[width=\textwidth]{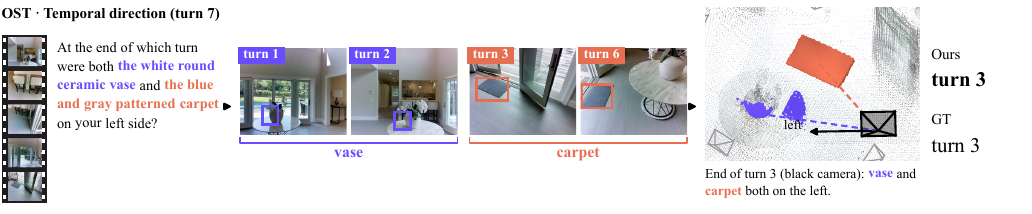}\\[12pt]
\includegraphics[width=\textwidth]{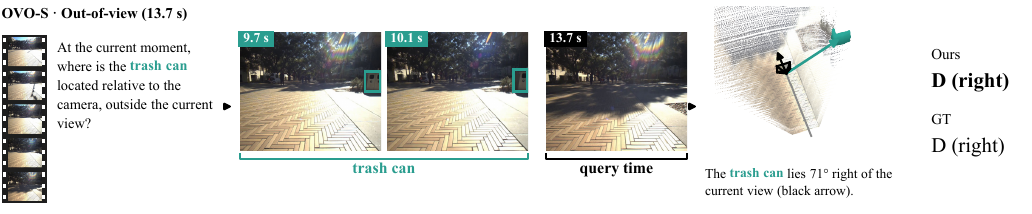}\\[12pt]
\includegraphics[width=\textwidth]{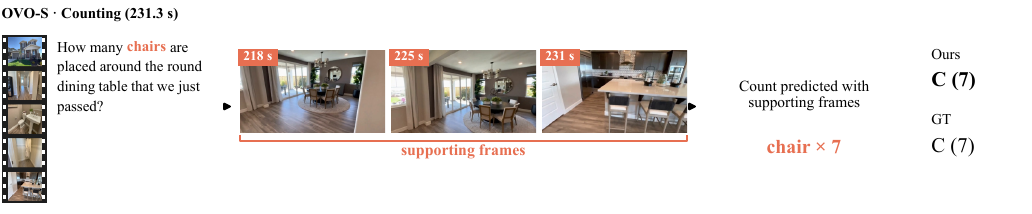}\\[3pt]
\caption{\textbf{Qualitative examples on OST-Bench and OVO-S-Bench.}
Examples use observations available by the query time to answer questions about agent states and previously observed objects.}
\label{fig:supp-demo-online}
\end{figure*}

\begin{figure}[!t]
\centering
\includegraphics[width=\textwidth]{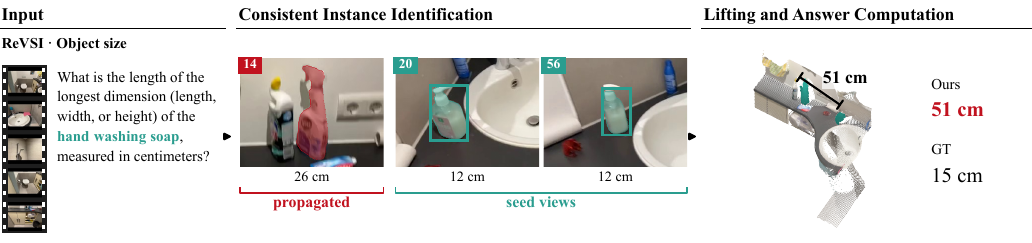}\\[3pt]
\includegraphics[width=\textwidth]{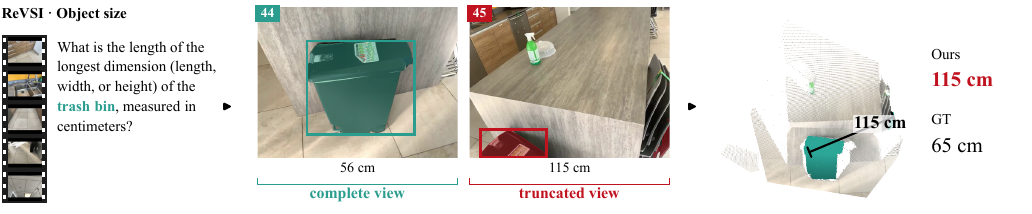}\\[3pt]
\includegraphics[width=\textwidth]{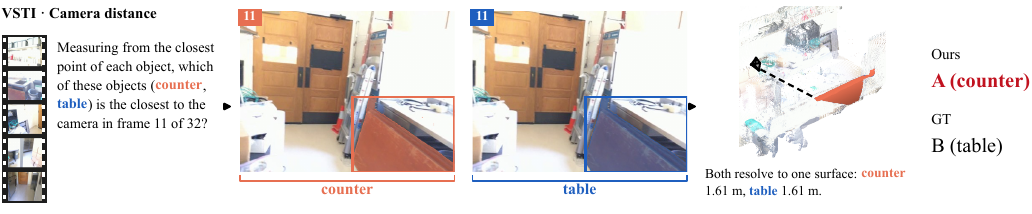}\\[3pt]
\caption{\textbf{Failure cases.}
Rows show propagation errors, extent-estimation errors, and instance confusion.
Red highlights the erroneous observations and predictions.}
\label{fig:supp-demo-fail}
\end{figure}

Figs.~\ref{fig:supp-demo-revsi} to \ref{fig:supp-demo-fail} illustrate predictions and failure cases across the evaluated benchmarks.
Each row presents the input question, selected instance observations, reconstructed geometry, and predicted answer alongside GT.

\paragraph{Static scenes.}
Fig.~\ref{fig:supp-demo-revsi} illustrates how complementary views support object extent estimation and cross-view spatial measurement.
In the table example, individual views yield partial size estimates, while their fused geometry recovers an extent of 99\,cm.
The TV and wall picture are observed in different frames, but their separation can be measured after lifting both into the shared coordinate system.

\paragraph{Camera motion and outdoor scenes.}
Fig.~\ref{fig:supp-demo-vsti-osi} illustrates camera-motion estimation and object-relative measurements on VSTI-Bench and OSI-Bench.
The outdoor example extends cross-view instance identification to a street scene containing five referenced objects.

\paragraph{Online settings.}
Fig.~\ref{fig:supp-demo-online} illustrates spatial queries over observations accumulated up to the query time.
The OST examples relate the agent's current state to earlier observations.
In OVO-S, a previously observed trash can is localized relative to the current camera even though it is no longer visible.

\paragraph{Failure cases.}
Fig.~\ref{fig:supp-demo-fail} illustrates three sources of error.
Mask propagation switches from hand soap to a nearby spray bottle, inflating the estimated size.
A truncated trash-bin observation produces an inaccurate geometric extent.
The counter and table are assigned to the same image region, preventing their distances from being distinguished.

\clearpage
\nobalance
\onecolumn

\section{Prompt and Output Example}
\label{sec:supp-prompts}

\noindent\begin{minipage}[t]{0.48\textwidth}
The following example presents the prompt and response of the adapted 4B identifier for a ReVSI question.
Each referenced instance is localized independently, while route landmarks are localized jointly using a single prompt.

\bigskip
\noindent\textbf{System prompt.}\par
{\fontsize{8.6}{10}\selectfont
\begin{verbatim}
Locate one target object in 64 ordered indoor
frames. The image position is its view_id from
1 to 64. Return two or three clear views,
each with one tight box for the target.
Use normalized 0-1000 coordinates.
Return JSON only.
\end{verbatim}
}
\end{minipage}\hfill
\begin{minipage}[t]{0.48\textwidth}
\noindent\textbf{User prompt.}\par
{\fontsize{8.6}{10}\selectfont
\begin{verbatim}
1:<image>
...
64:<image>

Question:
If I am standing by the floor lamp and facing
the wall picture, is the standing fan to my
left, right, or back?
An object is to my back if I would have to
turn at least 135 degrees in order to face it.

Target to locate: "floor lamp"
Return {"observations":[{"view_id":1,
"bbox":[x1,y1,x2,y2]}]}.
\end{verbatim}
}
\end{minipage}\par

\bigskip
\noindent\textbf{Model response.}\par
{\fontsize{8.6}{10}\selectfont
\begin{verbatim}
{"observations":[{"view_id":10,"bbox":[834,81,994,312]},{"view_id":54,"bbox":[408,6,908,658]}]}
\end{verbatim}
}

\end{document}